\documentclass[10pt,twocolumn,letterpaper]{article}
\usepackage[pagenumbers]{cvpr}

\usepackage{pifont}
\usepackage{threeparttable}
\usepackage{array}
\usepackage{tabularx}
\usepackage{makecell}
\usepackage{colortbl}
\usepackage{multirow}
\usepackage{placeins}
\usepackage{dblfloatfix}

\providecolor{panoBestGreen}{HTML}{236B45}
\providecolor{panoSecondGreen}{HTML}{DDEEDF}

\definecolor{tabfirst}{rgb}{0.68,0.85,0.68}
\definecolor{tabsecond}{rgb}{0.86,0.95,0.86}
\newcommand{\cfirst}{\cellcolor{tabfirst}\bfseries}
\newcommand{\csecond}{\cellcolor{tabsecond}}

\definecolor{cvprblue}{rgb}{0.21,0.49,0.74}
\usepackage[pagebackref,breaklinks,colorlinks,allcolors=cvprblue]{hyperref}

\def\confName{CVPR}
\def\confYear{2027}

\title{Lorikeet: A Unified Multimodal Model for Panoramic Photography, \\ Perception, and Editing}

\author{%
Junsong Zhang\textsuperscript{1*} \quad
Ziyang Wang\textsuperscript{1*} \quad
Chunyu Lin\textsuperscript{1} \quad
Lang Nie\textsuperscript{2} \quad
Zhijie Shen\textsuperscript{1} \quad \\[2pt]
Yinxi He\textsuperscript{1} \quad
Rongxin Xu\textsuperscript{3} \quad
Tao Hu\textsuperscript{3} \quad
Huaida Liu\textsuperscript{3} \quad
Kang Liao\textsuperscript{4\textdagger} \\[4pt]
{\small
\textsuperscript{1}\,Beijing Jiaotong University \quad
\textsuperscript{2}\,Chongqing University of Posts and Telecommunications} \\
{\small
\textsuperscript{3}\,DJI \quad
\textsuperscript{4}\,Nanyang Technological University} \\[3pt]
{\small
\textsuperscript{*}\,Co-first Authors. \quad
\textsuperscript{\textdagger}\,Project Lead.} \\[5pt]
{\small \textbf{Project Page:}\enspace
\url{https://oceanwzy.github.io/Lorikeet/}}%
}

\begin{document}

\twocolumn[{%
    \renewcommand{\twocolumn}[1][]{#1}
    \maketitle

    \begin{center}
        \includegraphics[width=0.97\textwidth]{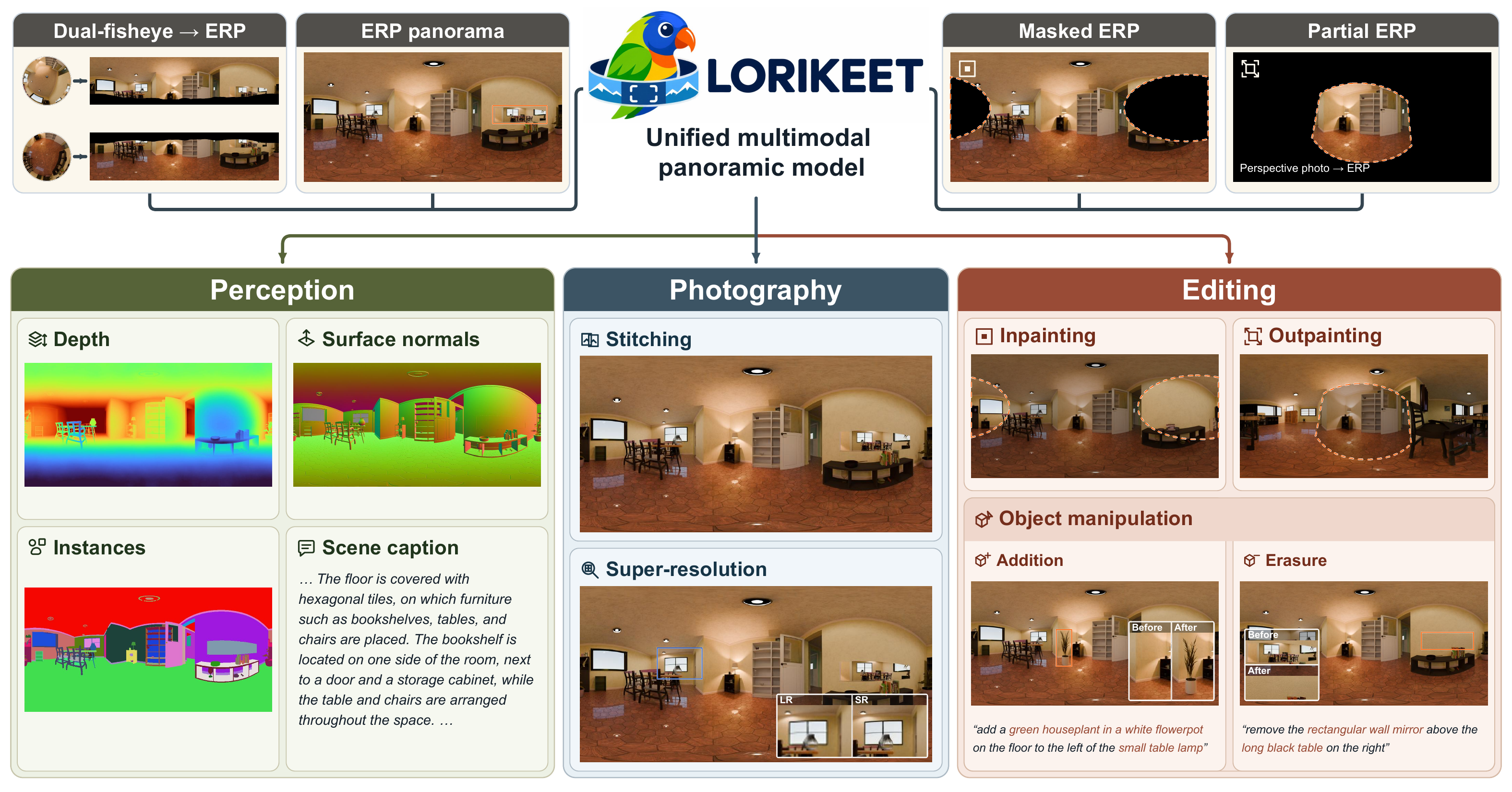}
        \captionof{figure}{\textbf{Lorikeet unifies panoramic photography, perception, and editing in one multimodal model.} From unstitched dual-fisheye views or equirectangular projection (ERP) panoramas, it supports panoramic stitching and super-resolution for photography; depth, surface normals, and instance prediction for perception; and inpainting, outpainting, and object addition and erasure for editing. It also generates view-consistent scene descriptions from ERP inputs. All tasks and inputs share one pipeline without task-specific heads or adapters.}
        \label{teasor}
    \end{center}
}]

\begin{abstract}
Consumer dual-fisheye panoramic cameras have made panoramic capture widely accessible, yet existing pipelines typically require stitching images before passing them to separate downstream models, each of which must independently handle the inherent panoramic properties (\textit{e.g.}, horizontal continuity and geometric distortion). Although some panoramic models support multiple tasks, they rely on stitched equirectangular projection (ERP) inputs, leaving dual-fisheye stitching as a separate step, and cover limited types of tasks. We present Lorikeet, which incorporates panoramic photography tasks like stitching, and further bridges panoramic perception and editing, making it the first multimodal model to unify 13 tasks in the panoramic community.
The model unifies panoramic vision tasks through prompt-guided generation on an ERP canvas and supports panoramic language tasks through view-consistent text generation across spherical orientations. Beyond unifying these tasks, Lorikeet extends input format to camera-native, unstitched dual-fisheye views while remaining compatible with a single ERP image. All tasks and both input formats share the same framework, without task-specific output heads or adapters. We also build a panoramic multi-task dataset for joint training. Our results on the constructed test set and public benchmarks demonstrate competitive performance compared with the specialized models. To promote the development of the panoramic community, we will release the code, model, and dataset.
\end{abstract}

\section{Introduction}
Panoramic images capture the full surroundings, providing a natural representation for spatial intelligence. As consumer-grade dual-fisheye cameras from manufacturers such as DJI and Insta360 make panoramic capture increasingly accessible, there is a growing need for panoramic models that directly process their native dual-fisheye outputs. However, existing panoramic vision methods typically first stitch dual-fisheye images into an equirectangular projection (ERP) panorama \cite{r14, r15, r32, r33}, which is then processed by separate task-specific networks for super-resolution \cite{r35, r36, r37}, depth estimation \cite{r12, r29}, surface normal prediction \cite{r7}, instance segmentation \cite{r34}, and panoramic editing \cite{r17, r18, r38}. This fragmented pipeline requires multiple models to independently learn continuity and distortion in ERP images.

Existing panoramic methods support multiple tasks through shared encoders or generative models, but typically focus on either perception or generation and take stitched ERP panoramas as input. For example, MTPano~\cite{r13} jointly predicts depth, surface normals, and semantics using a shared encoder, while retaining task-specific decoders and a fixed ERP input format. Canvas360~\cite{r17} learns panoramic geometric priors through joint RGB–depth pretraining and supports style transfer, inpainting, outpainting, and object manipulation within a generative framework, but offers limited support for panoramic understanding. Recently, unified multimodal models~\cite{r8,r9,r10,r11,r19} have integrated image understanding and generation within a single framework. However, these models primarily target perspective images with limited fields of view. Extending their capabilities to panoramic understanding and generation directly from camera-native, unstitched dual-fisheye observations remains an open challenge for panoramic spatial reasoning and immersive applications.

To address these limitations, we present \textbf{Lorikeet}, a unified multimodal model for panoramic photography, perception, and editing, as shown in Fig.~\ref{teasor}. It supports both unstitched dual-fisheye views and ERP panoramas through two image input branches. In the dual-fisheye mode, the branches receive the two fisheye views; in the ERP mode, one branch receives a complete panorama while the other is marked invalid, with the same model used in both modes. Our unified model produces image-form outputs for photography, dense perception, and editing through prompt-guided generation, while view-consistent text generation supports panoramic understanding. 

Specifically, Lorikeet combines a large language model with a flow-matching diffusion Transformer. The input images are encoded as conditioning latents, and all generative tasks are performed on a shared ERP canvas. In this way, Lorikeet supports 13 tasks, including panoramic stitching; depth estimation, surface normal prediction, instance segmentation, and super-resolution with either dual-fisheye or ERP inputs; panoramic inpainting, outpainting, and object manipulation; and view-consistent panoramic understanding. To train these tasks jointly, we build a panoramic multi-task dataset from rendered scenes, real-world panoramas, and public indoor datasets. The dataset contains about 265K training and 41K test samples summed over all tasks (see the supplementary material for per-task counts).

Our contributions are summarized as follows.

\begin{itemize}
    \item Lorikeet is the first unified multimodal model for panoramic photography, perception, and editing, supporting 13 tasks. It shares the same model across camera-native, unstitched dual-fisheye views, and ERP panoramas without task-specific output heads or adapters.
    \item We build a panoramic dataset for all 13 tasks, comprising about 265K training and 41K test high-quality samples.
    \item Evaluations on the constructed test set and public benchmarks demonstrate competitive performance compared with specialized models across 13 tasks.
\end{itemize}

\begin{figure*}[t]
    \centering
    \setlength{\abovecaptionskip}{8pt}
    \setlength{\belowcaptionskip}{0pt}
    \includegraphics[width=\textwidth]
        {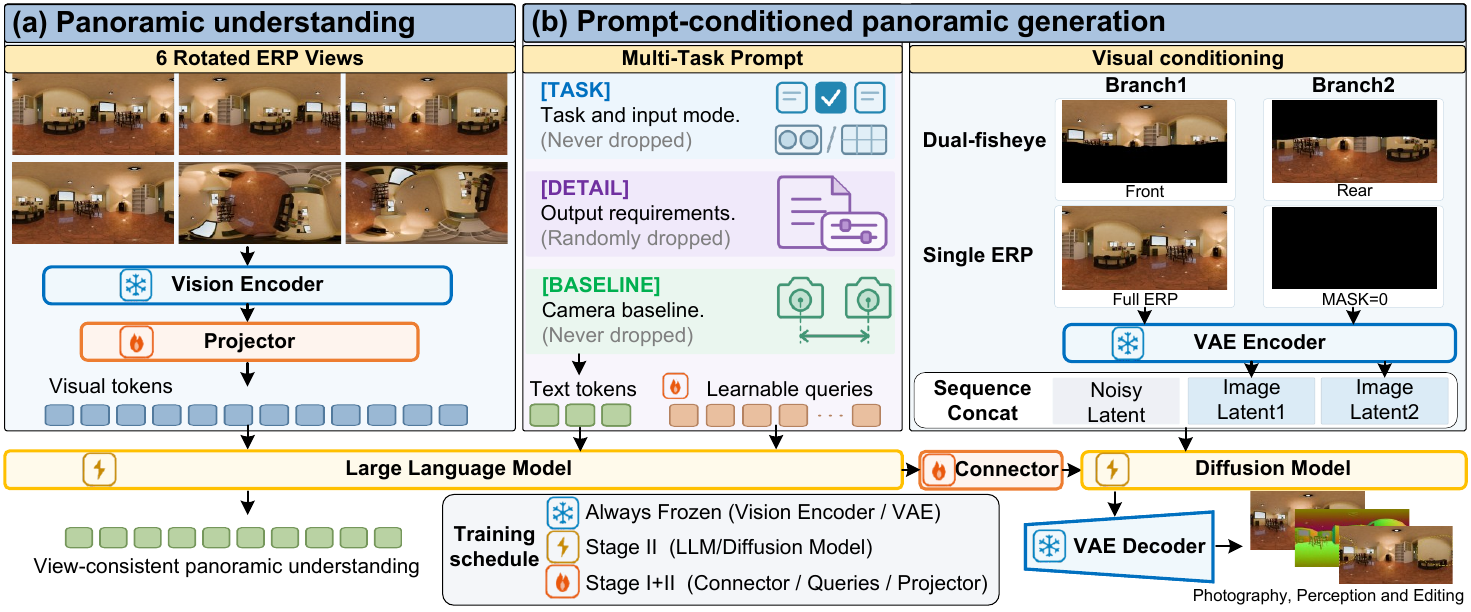}
    \caption{\textbf{Overview of Lorikeet.} An LLM supports
    (a) view-consistent panoramic understanding from rotated ERP views
    and (b) prompt-guided panoramic generation from camera-native,
    unstitched dual-fisheye views or ERP panoramas.
    By combining understanding and generation, Lorikeet unifies
    panoramic photography, perception, and editing within a single framework.}
    \label{overview}
\end{figure*}

\section{Related Work}
\noindent\textbf{Panoramic Photography.} Panoramic photography involves stitching dual-fisheye views into panoramas and enhancing their resolution. Classical stitching relies on feature matching and homography estimation \cite{r14,r15}, while learning-based methods learn alignment and blending \cite{r22}, and depth-aware methods handle parallax explicitly \cite{r23}. WSSN \cite{r32} jointly learns color correction, warping, and blending under weak supervision for panoramic stitching. Diffusion-based stitching \cite{r33} combines coarse alignment with position-aware outpainting to address parallax and lighting or style variations. Beyond stitching, OmniSSR \cite{r35} combines pretrained Stable Diffusion priors with tangent projections for zero-shot panoramic super-resolution, whereas OSRLLDM \cite{r36} uses latitude-aware encoding and pixel-aware control in latent diffusion to balance perceptual quality and fidelity. Further approaches explore this task \cite{r4,r5,r37}. Unlike these task-specific methods, Lorikeet unifies stitching and super-resolution with panoramic perception and editing in a single generative backbone.

\noindent\textbf{Panoramic Perception.} Panoramic perception covers depth, surface normals, instance segmentation, and scene understanding. Dense prediction must handle ERP distortion and continuity. PanoFormer \cite{r12} uses deformable attention on spherical tangent planes for depth estimation, while PGFuse \cite{r70} mitigates distortion in multi-projection fusion with latitude-aware PanoGabor filters. Other depth methods use spherical convolutions \cite{r24}, multi-projection fusion \cite{r29}, or distortion-aware attention \cite{r20}. Surface normal estimation \cite{r7} and segmentation \cite{r16,r34,r39,r40} face similar challenges but are typically modeled separately. MTPano \cite{r13} jointly predicts depth, normals, and semantics via dual-stream feature disentanglement and cross-task interactions, retaining task-specific branches. Beyond dense prediction, Panoramic understanding further requires coherent descriptions integrating views across directions. Unlike large multimodal models \cite{r8,r9,r10,r11}, which share visual and textual processing without targeting panoramas, Lorikeet unifies image-based dense prediction and text-based panoramic understanding in one multimodal model.

\noindent\textbf{Panoramic Editing.} Panoramic editing covers inpainting missing regions, outpainting beyond the observed field of view, and manipulating objects through addition or erasure. Prior work explores completion from partial observations \cite{r30,r72,r73,r74,r18,cylin_painting} and conditional generation and editing \cite{r38,r75,r76,r71,r17}. PanoDiffusion \cite{r18} uses bimodal latent diffusion for panoramic outpainting and progressive camera rotations to reduce seams. BIPS \cite{r30} reconstructs complete RGB-D panoramas from sparse observations. PAR \cite{r38} unifies text- and image-conditioned generation via masked autoregressive modeling. SE360 \cite{r76} uses hierarchical data construction for panoramic object editing. Built on FLUX, Canvas360 \cite{r17} supports inpainting, outpainting, and object manipulation through geometry-aware pretraining and unified conditional modeling. Lorikeet integrates these editing tasks with panoramic photography and dense perception in a shared, task-prompt-guided generative framework.


\noindent\textbf{Unified Multimodal Models.} Unified models combine multimodal understanding and generation~\cite{r79,r80,r82,r81,r10,r8,r9,r85,r77,r78,r11,r26,r19,liao2026puffin}. Chameleon~\cite{r79}, Janus~\cite{r82}, and Show-o~\cite{r10} integrate these capabilities through discrete-token modeling, decoupled visual pathways, or autoregression with discrete diffusion. MetaQuery~\cite{r11} and Puffin~\cite{r19} connect multimodal language models to diffusion generators using learnable queries and connectors, with Puffin also incorporating camera parameters. Following this connector-based paradigm, Lorikeet conditions a flow-matching diffusion Transformer~\cite{r31} on text and two validity-masked reference branches, supporting panoramic photography, perception, and editing directly from unstitched dual-fisheye inputs.

\section{Method}
As shown in Fig.~\ref{overview}, Lorikeet formulates twelve generative tasks spanning panoramic photography, dense perception, and editing as conditional generation on an ERP canvas. This shared output format allows the tasks to use a single diffusion model without task-specific output heads or adapters. A shared large language model (LLM) provides prompt representations for generation and produces scene descriptions for panoramic understanding.

In the generative pathway, the LLM processes task prompts together with learnable queries, whose hidden states are mapped to diffusion conditions by a connector. Two image input branches provide spatial conditions from dual-fisheye or ERP inputs. In the understanding pathway, panoramic features extracted by a frozen vision encoder are projected into the same LLM.

\subsection{Versatile Panoramic Generation}
\subsubsection{Task Output Representations}
Lorikeet unifies twelve panoramic vision tasks bridged by image generation~\cite{gabeur2026image}. To share the same VAE and diffusion model across these tasks, we represent RGB panoramas and dense prediction targets as three-channel ERP maps with task-specific prompts.
Specifically, stitching, super-resolution, inpainting, outpainting, and object manipulation output RGB panoramas. Surface normals are converted from the world frame to each pixel's local tangent frame, with unit-vector components stored in the RGB channels. Instances are sorted by pixel area and rendered in distinct colors from a fixed 256-color palette. Depth is replicated across three channels to match the RGB output space. All outputs have a resolution of $1024 \times 512$ and are normalized to $[-1,1]$.

\subsubsection{Task Prompt Conditioning}
To distinguish tasks within the shared diffusion model, we use structured prompts that separate task identity from output requirements. The [TASK] field specifies the task type and input mode, while [DETAIL] defines the output requirements. The [BASELINE] field provides the physical baseline or marks it as unknown using a consistent text template.

For classifier-free guidance (CFG), we randomly drop [DETAIL] with a probability of 10\% during training while always retaining [TASK]. At inference, the unconditional path is computed using the same prompt with [DETAIL] omitted and [TASK] retained, keeping the task specification fixed during guidance. The LLM processes the prompt together with learnable queries, whose final-layer hidden states are projected by the connector into a conditioning sequence for the diffusion model.

\subsubsection{Visual Conditioning}
While task prompts specify what to generate, visual conditions provide image content and indicate which regions contain valid observations. We use two image input branches to accommodate dual-fisheye or ERP inputs.

Let $\mathbf{x}_k$ and $\mathbf{m}_k$ denote the image and valid mask of the $k$-th input branch, where $k \in \{1,2\}$. We use the Gaussian posterior mean $\mathcal{E}(\mathbf{x}_k)$ from the frozen VAE encoder as the image latent. The mask embedding is added element-wise to obtain the branch condition
\begin{equation}
\mathbf{c}_k = \mathcal{E}(\mathbf{x}_k) + \mathrm{Conv}_{\text{circ}}(\mathbf{m}_k), \qquad k \in \{1,2\},
\end{equation}
where $\mathrm{Conv}_{\text{circ}}$ is a convolutional layer with circular padding along the ERP width. Its weights are initialized to zero.
The noisy target latent $\mathbf{z}_\sigma$ and the two branch conditions $\mathbf{c}_1,\mathbf{c}_2$ are concatenated along the sequence dimension as $[\mathbf{z}_\sigma;\mathbf{c}_1;\mathbf{c}_2]$ for joint processing by the diffusion model. The three sequences share the same height and width coordinates in their rotary positional embeddings and are distinguished by their index coordinates. 


\subsubsection{Task Supervision}
\label{Task-Adaptive}
Most generative tasks use the shared flow-matching objective without additional task-specific supervision. Stitching, super-resolution, inpainting, outpainting, and object manipulation predict RGB panoramas, while depth estimation maps sky and out-of-range pixels to the far-depth bound; thus, their targets remain well-defined across the panorama. Two tasks require special handling: surface normals are undefined in sky regions, and discrete instance labels must remain distinguishable across adjacent instances.

\noindent\textbf{Surface Normal Supervision.} Sky regions have no valid surface normal targets and are represented by zero-vector placeholders. We exclude these regions from supervision to avoid fitting the placeholders. The sky mask is obtained from pixels where all three ground-truth channels are close to zero, without requiring additional annotations. It is then downsampled to construct a latent-space weight map for the flow matching loss.

\noindent\textbf{Discriminative Regularization for Instance Segmentation.} Instance IDs are decoded by matching predicted colors to the nearest entries in a fixed palette. Since the shared regression objective does not explicitly separate instances, adjacent instances may receive similar colors. We therefore apply discriminative regularization to the decoded clean-latent estimate. For noisy latent $\mathbf{z}_\sigma=(1-\sigma)\mathbf{z}_0+\sigma\boldsymbol{\epsilon}$, where $\sigma\in(0,1)$ and $\boldsymbol{\epsilon}$ is Gaussian noise, the model predicts velocity $\mathbf{v}_\theta$ toward target $\boldsymbol{\epsilon}-\mathbf{z}_0$. The clean-latent estimate is
\begin{equation}
\widehat{\mathbf{z}}_0 = \mathbf{z}_\sigma - \sigma\mathbf{v}_\theta(\mathbf{z}_\sigma, \mathbf{c}_{1:2}, \mathbf{p}),
\end{equation}
where $\mathbf{c}_{1:2}$ and $\mathbf{p}$ denote the view and prompt conditions. We decode $\widehat{\mathbf{z}}_0$ with the frozen VAE decoder and apply the regularizer to promote within-instance consistency and between-instance separation. Further details are provided in the supplementary material.


\subsection{View-Consistent Panoramic Understanding}
The understanding pathway uses the shared LLM to generate scene descriptions from panoramic inputs. A frozen vision encoder extracts ERP features, and a projection layer maps them into the LLM's input space. The LLM processes these features together with the text prompt and is trained with cross-entropy loss to generate descriptions autoregressively through its native output head.

ERP images reprojected to different orientations depict the same scene with different spatial layouts. To encourage consistent understanding across these layouts, we use six canonical orientations comprising four horizontal rotations and two polar reprojections. During training, we randomly sample a subset of these orientations and supervise the corresponding ERP views with the same reference description.

\subsection{Training Recipe}
Our training proceeds in two stages. In the first stage, we freeze the language and diffusion models and train only the connector, projection layers, learnable queries, and mask embeddings for 5,000 optimizer steps. The second stage starts from the first-stage checkpoint and jointly fine-tunes the language and diffusion models across all tasks for 10,000 steps. The instance-level discriminative regularizer is enabled only in stage two, with its coefficient linearly ramped to 0.1 over the first 1,000 optimizer steps. At each optimizer step, gradients are accumulated across equally sampled tasks, with one sample from a single task processed per forward pass. Detailed training settings are provided in the supplementary material.

\subsection{Training Objective}
We jointly optimize panoramic generation and understanding using velocity regression for generative tasks and cross-entropy loss for text generation. Both training stages use the overall objective
\begin{equation}
\mathcal{L} = \sum_{t \in \mathcal{T}_{\mathrm{gen}}}\lambda_t \mathcal{L}_t + \lambda_{\mathrm{und}} \mathcal{L}_{\mathrm{und}},
\end{equation}
where $\mathcal{T}_{\mathrm{gen}}$ denotes the twelve generative tasks, $\mathcal{L}_t$ is the loss for task $t$, and $\mathcal{L}_{\mathrm{und}}$ is the panoramic-understanding cross-entropy loss. Generative losses use weighted velocity regression and the task-specific supervision in Sec.~\ref{Task-Adaptive}. We set $\lambda_t=1.0$ for all generative tasks and $\lambda_{\mathrm{und}}=0.2$. 


\begin{table*}[t]
 \centering    \caption{\textbf{Quantitative comparisons across panoramic tasks.}
    We color the \colorbox{tabfirst}{\textbf{best}} and
    \colorbox{tabsecond}{second best} results within each task.
    For (g) and (h), subscripts $\mathrm{f}$, $\mathrm{m}$,
    and $\mathrm{k}$ denote the full image, missing region,
    and known region, respectively.}
    \setlength{\belowcaptionskip}{1pt}
    \label{tab:panoramic_comparison}

    \scriptsize
    \setlength{\tabcolsep}{1.8pt}
    \setlength{\parskip}{0pt}
    \setlength{\aboverulesep}{1.4pt}
    \setlength{\belowrulesep}{1.4pt}
    \renewcommand{\arraystretch}{1.18}

    \ifdefined\panoNaturalWidth\else
        \newlength{\panoNaturalWidth}
    \fi
    \ifdefined\panoProbeWidth\else
        \newlength{\panoProbeWidth}
    \fi
    \ifdefined\panoSegWidth\else
        \newlength{\panoSegWidth}
    \fi
    \ifdefined\panoUnderstandingWidth\else
        \newlength{\panoUnderstandingWidth}
    \fi
    \ifdefined\panoCompletionWidth\else
        \newlength{\panoCompletionWidth}
    \fi

    \setlength{\panoNaturalWidth}{0.492\textwidth}

    \def\panoMeasure#1#2{%
        \settowidth{\panoProbeWidth}{%
            \begin{tabular}{@{}#1@{}}
                #2
            \end{tabular}%
        }%
        \ifdim\panoProbeWidth>\panoNaturalWidth
            \setlength{\panoNaturalWidth}{\panoProbeWidth}%
        \fi
    }

    \def\panoMeasureAdjusted#1#2#3{%
        \settowidth{\panoProbeWidth}{%
            \begin{tabular}{@{}#2@{}}
                #3
            \end{tabular}%
        }%
        \setlength{\panoProbeWidth}{#1\panoProbeWidth}%
        \ifdim\panoProbeWidth>\panoNaturalWidth
            \setlength{\panoNaturalWidth}{\panoProbeWidth}%
        \fi
    }

    \def\panoRenderAt#1#2#3{%
        \resizebox{\linewidth}{!}{%
            \begin{tabular*}{#1}{
                @{\extracolsep{\fill}}#2@{}
            }
                #3
            \end{tabular*}%
        }%
    }

    \def\panoRender#1#2{%
        \panoRenderAt{\panoNaturalWidth}{#1}{#2}%
    }

    \def\panoTitle#1{%
        \textbf{#1}\par\vspace{0pt}%
    }

    \def\panoRowGap{\par\vspace{3pt}\noindent}

    \def\panoStitching{%
        \toprule
        Method & Venue/Year
        & PSNR$\uparrow$
        & SSIM$\uparrow$
        & WS-SSIM$\uparrow$
        & SSIM$_{\mathrm{ov}}\uparrow$ \\
        \midrule
        WSSN \cite{r32} & ECCV~2022
        & 20.48 & \csecond 0.7937
        & \csecond 0.7713 & 0.8046 \\
        PixelStitch \cite{r22} & ICCV~2025
        & \csecond 22.64 & 0.7039
        & 0.7025 & \csecond 0.8453 \\
        \midrule
        Ours & \multicolumn{1}{c}{--}
        & \cfirst \textbf{29.76}
        & \cfirst \textbf{0.8894}
        & \cfirst \textbf{0.8758}
        & \cfirst \textbf{0.8816} \\
        \bottomrule
    }

    \def\panoSuperResolution{%
        \toprule
        Method & Venue/Year
        & WS-PSNR$\uparrow$
        & WS-SSIM$\uparrow$
        & FID$\downarrow$
        & LPIPS$\downarrow$
        & DISTS$\downarrow$ \\
        \midrule
        OmniSSR \cite{r35} & ECCV~2024
        & \cfirst \textbf{29.819}
        & \cfirst \textbf{0.8870}
        & \csecond 2.047 & 0.0776 & 0.0708 \\
        OSRLLDM \cite{r36} & Inf.~Fusion~2025
        & 29.680 & 0.8613
        & 4.691 & 0.0947 & 0.0830 \\
        \midrule
        Ours (ERP) & \multicolumn{1}{c}{--}
        & \csecond 29.685 & \csecond 0.8638
        & \cfirst \textbf{1.793}
        & \cfirst \textbf{0.0361}
        & \cfirst \textbf{0.0251} \\
        Ours (DF) & \multicolumn{1}{c}{--}
        & 27.497 & 0.8284
        & 2.478 & \csecond 0.0478 & \csecond 0.0299 \\
        \bottomrule
    }

    \def\panoDepth{%
        \toprule
        Method & Venue/Year
        & AbsRel$\downarrow$
        & RMSE$\downarrow$
        & $\delta_1\uparrow$
        & $\delta_2\uparrow$
        & $\delta_3\uparrow$ \\
        \midrule
        PanDA \cite{r58} & CVPR~2025
        & 0.1066 & 2.5575
        & 0.8902 & 0.9624 & 0.9824 \\
        VGGT-360 \cite{r69} & CVPR~2026
        & 0.1131 & 2.5111
        & 0.8925 & 0.9593 & 0.9797 \\
        MTPano \cite{r13} & SIGGR.~2026
        & 0.1104 & 2.5072
        & 0.9032 & 0.9649 & 0.9827 \\
        DAP \cite{r48} & CVPR~2026
        & 0.1101 & 2.8836
        & 0.9091 & 0.9674 & \csecond 0.9843 \\
        \midrule
        Ours (ERP, w/o ensemble) & \multicolumn{1}{c}{--}
        & 0.1072 & 2.6950
        & 0.9227 & 0.9680 & 0.9842 \\
        Ours (DF, w/o ensemble) & \multicolumn{1}{c}{--}
        & 0.1164 & 2.7735
        & 0.9211 & 0.9666 & 0.9813 \\
        Ours (ERP, w/ ensemble) & \multicolumn{1}{c}{--}
        & \cfirst \textbf{0.0967}
        & \cfirst \textbf{2.4320}
        & \cfirst \textbf{0.9321}
        & \cfirst \textbf{0.9736}
        & \cfirst \textbf{0.9858} \\
        Ours (DF, w/ ensemble) & \multicolumn{1}{c}{--}
        & \csecond 0.1036
        & \csecond 2.5066
        & \csecond 0.9294
        & \csecond 0.9718
        & 0.9842 \\
        \bottomrule
    }

    \def\panoNormal{%
        \toprule
        Method & Venue/Year
        & Mean$\downarrow$
        & $<11.25^\circ\uparrow$
        & $<22.5^\circ\uparrow$
        & $<30^\circ\uparrow$ \\
        \midrule
        PanoNormal \cite{r7} & ICXR~2025
        & 18.038 & 0.5038 & 0.7104 & 0.7954 \\
        MTPano \cite{r13} & SIGGR.~2026
        & 17.465 & 0.4998 & 0.7396 & 0.8197 \\
        \midrule
        Ours (ERP) & \multicolumn{1}{c}{--}
        & \cfirst \textbf{14.295}
        & \cfirst \textbf{0.6418}
        & \cfirst \textbf{0.8121}
        & \cfirst \textbf{0.8658} \\
        Ours (DF) & \multicolumn{1}{c}{--}
        & \csecond 14.428
        & \csecond 0.6370
        & \csecond 0.8092
        & \csecond 0.8642 \\
        \bottomrule
    }

    \def\panoSegmentation{%
        \toprule
        Method & Venue/Year
        & mIoU$_{\mathrm{pt}}\uparrow$
        & mBO$\uparrow$
        & mBO$_{\mathrm{seam}}\uparrow$
        & mBO$_{\mathrm{wrap}}\uparrow$
        & mBO$_{\mathrm{polar}}\uparrow$
        & P@0.5$\uparrow$
        & R@0.5$\uparrow$
        & RQ$\uparrow$
        & SQ$\uparrow$
        & PQ$\uparrow$ \\
        \midrule
        Mask2Former \cite{r66} & CVPR~2022
        & 0.461 & 0.530
        & 0.659 & 0.706 & 0.570
        & \cfirst\textbf{0.781}
        & \cfirst\textbf{0.592}
        & \cfirst\textbf{0.668}
        & 0.799
        & \csecond 0.538 \\
        MultiPanoWise \cite{r59} & CVPRW~2024
        & 0.404 & 0.457
        & 0.569 & 0.612 & 0.500
        & 0.284 & 0.403 & 0.319
        & 0.732 & 0.247 \\
        gen2seg \cite{r55} & ICLR~2026
        & \cfirst\textbf{0.471}
        & 0.533 & 0.649 & 0.694 & 0.572
        & 0.359 & 0.520 & 0.422
        & 0.765 & 0.329 \\
        \midrule
        Ours (ERP) & \multicolumn{1}{c}{--}
        & \csecond 0.468
        & \cfirst\textbf{0.534}
        & \cfirst\textbf{0.684}
        & \cfirst\textbf{0.742}
        & \cfirst\textbf{0.592}
        & \csecond 0.770
        & \csecond 0.569
        & \csecond 0.649
        & \cfirst\textbf{0.821}
        & \cfirst\textbf{0.540} \\
        Ours (DF) & \multicolumn{1}{c}{--}
        & 0.464
        & \csecond 0.531
        & \csecond 0.682
        & \csecond 0.740
        & \csecond 0.592
        & 0.766 & 0.566 & 0.646
        & \csecond 0.821
        & 0.537 \\
        \bottomrule
    }

    \def\panoUnderstanding{%
        \toprule
        Method & Venue/Year
        & $C\uparrow$
        & R@1 (\%)$\uparrow$ \\
        \midrule
        Janus-Pro-7B \cite{r81}
        & Preprint~2025 & 0.8344 & 36.23 \\
        Qwen3-VL-30B-A3B \cite{r67}
        & Preprint~2025 & \csecond 0.8786
        & \cfirst\textbf{49.83} \\
        Free360 \cite{r83}
        & ECCV~2026 & 0.7544 & 28.86 \\
        Qwen3.8-27B \cite{r84}
        & Model~2026 & 0.8407 & 41.94 \\
        \midrule
        Ours & \multicolumn{1}{c}{--}
        & \cfirst\textbf{0.9055}
        & \csecond 46.17 \\
        \bottomrule
    }

    \def\panoCompletion{%
        \toprule
        & & \multicolumn{8}{c}{
            \textbf{(g) Panoramic inpainting}}
          & \multicolumn{8}{c}{
            \textbf{(h) Panoramic outpainting}} \\
        \cmidrule(lr){3-10}
        \cmidrule(lr){11-18}
        Method & Venue/Year
        & PSNR$_{\mathrm{f}}\uparrow$
        & SSIM$_{\mathrm{f}}\uparrow$
        & LPIPS$_{\mathrm{f}}\downarrow$
        & PSNR$_{\mathrm{m}}\uparrow$
        & SSIM$_{\mathrm{m}}\uparrow$
        & LPIPS$_{\mathrm{m}}\downarrow$
        & PSNR$_{\mathrm{k}}\uparrow$
        & SSIM$_{\mathrm{k}}\uparrow$
        & PSNR$_{\mathrm{f}}\uparrow$
        & SSIM$_{\mathrm{f}}\uparrow$
        & LPIPS$_{\mathrm{f}}\downarrow$
        & PSNR$_{\mathrm{m}}\uparrow$
        & SSIM$_{\mathrm{m}}\uparrow$
        & LPIPS$_{\mathrm{m}}\downarrow$
        & PSNR$_{\mathrm{k}}\uparrow$
        & SSIM$_{\mathrm{k}}\uparrow$ \\
        \midrule
        PanoDiffusion \cite{r18} & ICLR~2024
        & 18.19 & 0.6075 & 0.2739
        & 12.87 & 0.3364 & 0.4212
        & 23.62 & 0.6893
        & 10.47 & 0.3399 & 0.6526
        & 9.60 & 0.2760 & 0.6779
        & 18.09 & 0.5765 \\
        PAR \cite{r38} & NeurIPS~2025
        & 18.80 & 0.7087 & 0.1972
        & 12.76 & 0.3511 & 0.3603
        & 28.25 & 0.8142
        & 12.36 & 0.4460 & 0.5403
        & 11.41 & 0.3714 & 0.5653
        & 24.26 & 0.7136 \\
        Canvas360 \cite{r17} & Preprint~2026
        & \csecond 22.67
        & \csecond 0.8148
        & \csecond 0.1133
        & \csecond 16.79
        & \csecond 0.4939
        & \csecond 0.2256
        & \csecond 31.04
        & \csecond 0.9068
        & \csecond 13.71
        & \csecond 0.4869
        & \csecond 0.4747
        & \csecond 12.73
        & \csecond 0.3970
        & \csecond 0.4976
        & \csecond 28.79
        & \csecond 0.8538 \\
        \midrule
        Ours & \multicolumn{1}{c}{--}
        & \cfirst\textbf{24.19}
        & \cfirst\textbf{0.8450}
        & \cfirst\textbf{0.0879}
        & \cfirst\textbf{18.04}
        & \cfirst\textbf{0.5243}
        & \cfirst\textbf{0.1828}
        & \cfirst\textbf{33.63}
        & \cfirst\textbf{0.9364}
        & \cfirst\textbf{14.34}
        & \cfirst\textbf{0.4991}
        & \cfirst\textbf{0.4225}
        & \cfirst\textbf{13.34}
        & \cfirst\textbf{0.4059}
        & \cfirst\textbf{0.4427}
        & \cfirst\textbf{30.68}
        & \cfirst\textbf{0.8877} \\
        \bottomrule
    }

    \panoMeasure{llcccc}{\panoStitching}
    \panoMeasure{llccccc}{\panoSuperResolution}
    \panoMeasure{llccccc}{\panoDepth}
    \panoMeasure{llcccc}{\panoNormal}
    \panoMeasureAdjusted{0.70}{llcccccccccc}{\panoSegmentation}
    \panoMeasureAdjusted{0.28}{llcc}{\panoUnderstanding}
    \panoMeasureAdjusted{0.492}{ll*{8}{c}*{8}{c}}{\panoCompletion}

    \setlength{\panoSegWidth}{1.422764228\panoNaturalWidth}
    \setlength{\panoUnderstandingWidth}{0.569105691\panoNaturalWidth}
    \setlength{\panoCompletionWidth}{2.032520325\panoNaturalWidth}

    \noindent
    \begin{minipage}[t]{0.492\textwidth}
        \vspace{0pt}
        \centering
        \panoTitle{(a) Panoramic stitching}
        \panoRender{llcccc}{\panoStitching}
        \par
    \end{minipage}\hfill%
    \begin{minipage}[t]{0.492\textwidth}
        \vspace{0pt}
        \centering
        \panoTitle{(b) Panoramic super-resolution}
        \panoRender{llccccc}{\panoSuperResolution}
        \par
    \end{minipage}

    \panoRowGap

    \begin{minipage}[c]{0.492\textwidth}
        \centering
        \panoTitle{(c) Panoramic depth estimation}
        \panoRender{llccccc}{\panoDepth}
        \par
    \end{minipage}\hfill%
    \begin{minipage}[c]{0.492\textwidth}
        \centering
        \panoTitle{(d) Surface normal estimation}
        \panoRender{llcccc}{\panoNormal}
        \par
    \end{minipage}

    \panoRowGap

    \begin{minipage}[c]{0.700\textwidth}
        \centering
        \panoTitle{(e) Panoramic instance segmentation}
        \panoRenderAt{\panoSegWidth}
            {llcccccccccc}{\panoSegmentation}
        \par
    \end{minipage}\hfill%
    \begin{minipage}[c]{0.280\textwidth}
        \centering
        \panoTitle{(f) Panoramic understanding}
        \panoRenderAt{\panoUnderstandingWidth}
            {llcc}{\panoUnderstanding}
        \par
    \end{minipage}

    \panoRowGap

    \begin{minipage}{\textwidth}
        \centering
        \panoRenderAt{\panoCompletionWidth}
            {ll*{8}{c}*{8}{c}}{\panoCompletion}
        \par
    \end{minipage}
\end{table*}

\section{Experiment}
\label{Experiment}
\subsection{ Datasets and Implementation Details}
\noindent\textbf{Datasets.} The supplementary material summarizes dataset sources and training and test set sizes.

\noindent\textbf{Implementation Details.} Lorikeet uses Qwen2.5-1.5B-Instruct~\cite{r87}, C-RADIOv3-H~\cite{r41}, and FLUX.2-klein-base-9B~\cite{r43} as its language model, vision encoder, and diffusion model, respectively. Sixty-four learnable queries pass language features to the diffusion model through a six-layer Transformer connector. Inputs are $1024 \times 512$; the VAE downsamples them by $8\times$, followed by $2 \times 2$ patch packing into a $32 \times 64$ token grid. Training uses 32 PPU-ZW810E accelerators (96 GB each) across four nodes.


\subsection{Comparison Results}
\subsubsection{Metrics}
\noindent\textbf{Stitching.} Following \cite{r22,r33}, we report PSNR and SSIM \cite{r50}. We additionally report WS-SSIM \cite{r53} and compute SSIM$_{\mathrm{ov}}$ in the overlap between input fisheye views. WS-SSIM averages the per-pixel SSIM map with weights proportional to the cosine of latitude, so that the score reflects distortion on the sphere rather than on the ERP grid.

\noindent\textbf{Super-Resolution.} Following \cite{r36,r37}, we report WS-PSNR \cite{r52}, WS-SSIM \cite{r53}, LPIPS \cite{r51}, and FID \cite{r54} to assess reconstruction fidelity, perceptual similarity, and distributional quality. We additionally report DISTS \cite{r65} to evaluate structural and textural similarity.

\noindent\textbf{Depth Estimation.}
Following \cite{r49}, we report AbsRel, RMSE, and threshold accuracies $\delta_i$, defined as the fraction of pixels satisfying $\max(\hat d/d,d/\hat d)<1.25^i$ for $i=1,2,3$, where $\hat d$ and $d$ denote predicted and ground-truth depth.

\noindent\textbf{Normal Estimation.} Following \cite{r13}, we report the mean angular error and the percentages of pixels with errors below $11.25^\circ$, $22.5^\circ$, and $30^\circ$.

\noindent\textbf{Instance Segmentation.}We evaluate class-agnostically and omit AP because color-coded outputs lack confidence scores. Following \cite{r55}, GT-point-assisted mIoU$_{\mathrm{pt}}$ averages IoU for instances selected by ground-truth centroids, using random in-mask points when centroids fall outside the masks. These points are used only for evaluation, not as model inputs. We also report mBO \cite{r56} and its variants for seam-touching instances (mBO$_{\mathrm{seam}}$), instances spanning $\pm180^\circ$ (mBO$_{\mathrm{wrap}}$), and polar instances (mBO$_{\mathrm{polar}}$). Under class-agnostic one-to-one matching at IoU $>0.5$, P@0.5 and R@0.5 measure precision and recall, RQ is their F1 score, SQ is the mean IoU of matched instances, and PQ reflects mask quality and missed or extra instances.

\noindent\textbf{Inpainting and Outpainting.} We report PSNR, SSIM \cite{r50}, and LPIPS \cite{r51} on the full image and missing region, and PSNR and SSIM on the known region. Subscripts $\mathrm{f}$, $\mathrm{m}$, and $\mathrm{k}$ denote these regions, respectively. LPIPS$_{\mathrm{m}}$ is computed within the missing-region bounding box.

\noindent\textbf{Panoramic Understanding.} We measure description consistency ($C$) by the mean pairwise cosine similarity across six spherical orientations, using normalized embeddings from the frozen \texttt{all-mpnet-base-v2} encoder. Scene retrieval R@1 measures whether each rotated description retrieves its panorama's original-orientation description among those generated by the same method. We average over rotated queries, give fractional credit for tied top matches, and report R@1 as a percentage.


\subsubsection{Quantitative Comparison}
\noindent\textbf{Stitching.} We evaluate panoramic stitching (Table~\ref{tab:panoramic_comparison}(a)) on 4,424 test panoramas from rendered and real-world scenes. We retrain WSSN~\cite{r32} and PixelStitch~\cite{r22} on our training set using their official implementations. Our method outperforms both baselines across all four metrics, with clear gains in PSNR and WS-SSIM. It also improves SSIM$_{\mathrm{ov}}$ over PixelStitch, indicating more accurate reconstruction in the overlap region between the input fisheye views.


\noindent\textbf{Super-Resolution.} We evaluate on4,424 test panoramas from rendered and real-world scenes (Table~\ref{tab:panoramic_comparison}(b)). OSRLLDM~\cite{r36} is retrained using its official implementation; OmniSSR~\cite{r35} is evaluated zero-shot with its official checkpoint. OmniSSR leads in WS-PSNR and WS-SSIM, while our ERP model surpasses OSRLLDM and approaches OmniSSR. Our method achieves the lowest FID, LPIPS, and DISTS, reducing them by 12.4\%, 53.5\%, and 64.5\% relative to OmniSSR. Despite lower scores than ERP,  dual-fisheye (DF) inputs retain lower LPIPS and DISTS than both baselines.

\noindent\textbf{Depth Estimation.} We evaluate on 811 held-out PanoInfinigen~\cite{r45} panoramas (Table~\ref{tab:panoramic_comparison}(c)). Competing methods are retrained with official implementations. For the training-free VGGT-360~\cite{r69}, we fine-tune its official pretrained weights, which outperforms its zero-shot setting.  All methods use per-image median scale alignment over $[0.1,50]$~m. Following the test-time ensembling strategy of the generative depth model Marigold~\cite{r86}, we report single-sample and three-sample ensemble results using different noise initializations. ERP ensembling achieves the best results across metrics, surpassing the strongest $\delta_1$ baseline, DAP~\cite{r48}, by 2.30 points. DF ensembling performs comparably without ERP conversion.

\noindent\textbf{Surface Normal Estimation.} We evaluate on 811 held-out PanoInfinigen~\cite{r45} panoramas (Table~\ref{tab:panoramic_comparison}(d)), retraining PanoNormal~\cite{r7} and MTPano~\cite{r13} with official implementations. ERP reduces mean angular error by 18.2\% relative to MTPano and improves accuracy below $11.25^\circ$ by 27.4\% over PanoNormal. DF performs comparably to ERP.

\noindent\textbf{Instance Segmentation.} We evaluate on 1,530 street-view panoramas (Table~\ref{tab:panoramic_comparison}(e)). Metrics are averaged over images, except for mIoU$_{\mathrm{pt}}$, which is averaged over instances. We retrain Mask2Former~\cite{r66} and gen2seg~\cite{r55} using their official implementations, and adapt MultiPanoWise~\cite{r59} from panoramic semantic to instance segmentation while retaining its backbone and training configuration. Ours (ERP) achieves the best mBO, all three panorama-specific mBO variants, SQ, and PQ; gen2seg obtains the highest mIoU$_{\mathrm{pt}}$, while Mask2Former leads in P@0.5, R@0.5, and RQ. Despite lower recall and RQ than Mask2Former, our method achieves higher PQ, indicating stronger matched-mask quality. ERP and DF yield comparable results.

\noindent\textbf{Panoramic Understanding.} We evaluate on 350 panoramas from the photography test pool, Matterport3D~\cite{r68}, and captured scenes. Baselines use official implementations and a shared prompt on complete ERP inputs; Free360~\cite{r83} follows its official pipeline with Qwen2.5-VL-7B-Instruct~\cite{r88}. Across six orientations (Table~\ref{tab:panoramic_comparison}(f)), our method achieves the highest consistency, 0.9055, and second-best R@1, 46.17\%, behind Qwen3-VL's \cite{r67} 49.83\%. Further results are in the supplementary material.

\clearpage

\begin{figure*}[p]
    \centering
    \includegraphics[
        width=\textwidth,
        height=0.99\textheight,
        keepaspectratio
    ]{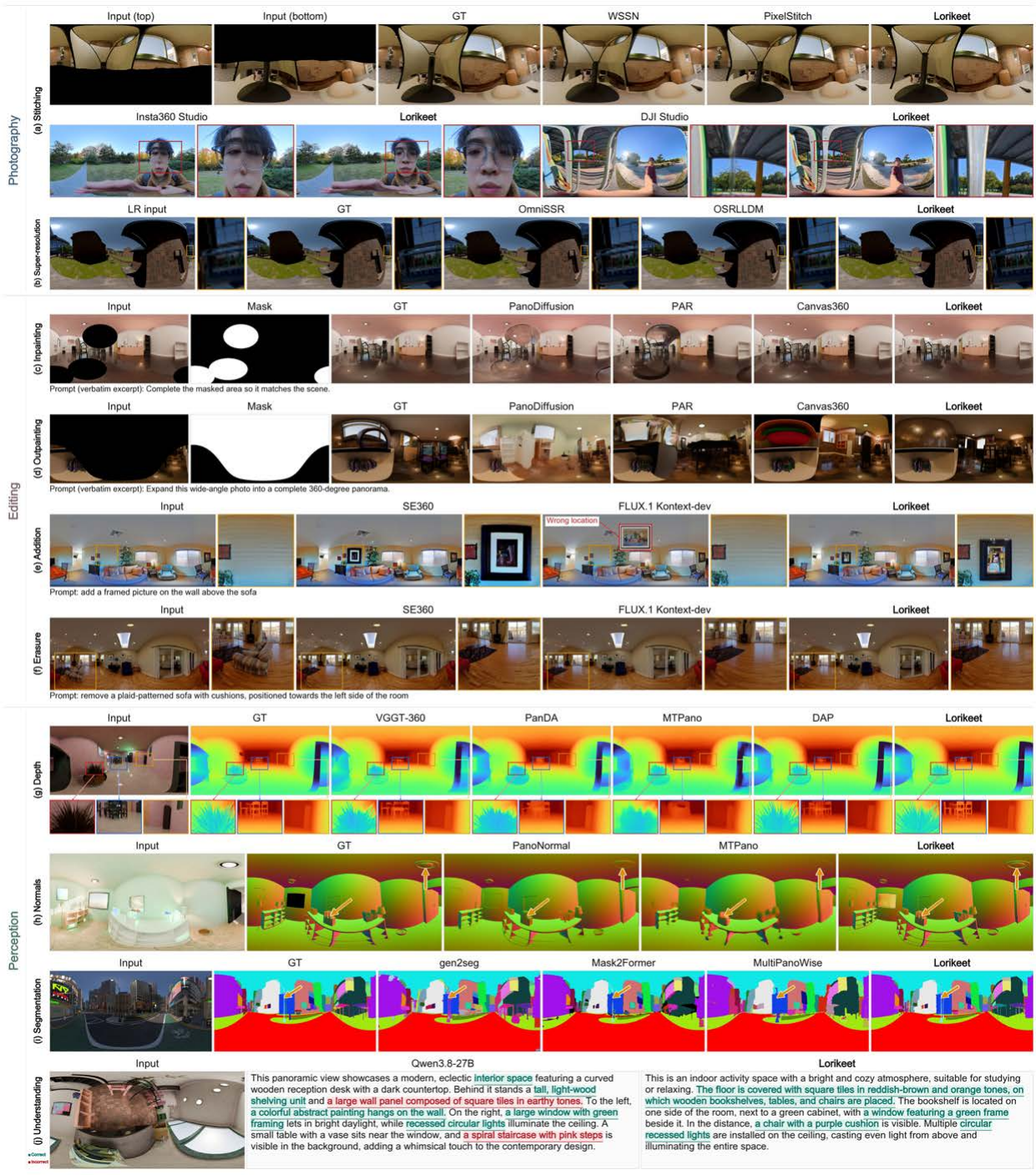}
\caption{\textbf{Qualitative comparisons of Lorikeet with competing methods across panoramic photography, editing, and perception.} Lorikeet better preserves scene alignment and visual details in photography, reconstructs missing regions and performs object manipulation more faithfully in editing, and captures clearer object boundaries and more accurate scene descriptions in perception. Green and red highlights in panoramic understanding indicate descriptions consistent and inconsistent with the input panorama, respectively.}
    \label{Qualitative}
\end{figure*}

\clearpage

\noindent\textbf{Inpainting and Outpainting.} We evaluate on 3,376 test panoramas from rendered and real-world scenes (Table~\ref{tab:panoramic_comparison}(g)--(h)). We retrain PanoDiffusion~\cite{r18}, PAR~\cite{r38}, and Canvas360~\cite{r17} with their official implementations, representing latent diffusion, masked autoregressive, and Transformer-based approaches, respectively. Our method leads across metrics, improving missing-region PSNR over Canvas360 by 1.25 dB for inpainting and 0.61 dB for outpainting, reducing LPIPS by 19.0\% and 11.0\%, and better preserving known regions for improved full-image quality.


\noindent\textbf{Performance on Public Datasets.} Following the evaluation protocol of MTPano~\cite{r13}, we report depth and surface normal estimation results on Structured3D~\cite{r46} and Stanford2D3D~\cite{r47} in the supplementary material.

\subsubsection{Qualitative Comparison}
Fig.~\ref{Qualitative} compares our method with competing methods across panoramic photography, editing, and perception.

\noindent\textbf{Photography.} In stitching, WSSN~\cite{r32} and PixelStitch~\cite{r22} show seams and misalignment under large near-field parallax and changing occlusions. Insta360 Studio shows breaks across the nearby face; DJI Studio aligns the background but disconnects the nearby frame and overstretches farther sections. Our method largely preserves foreground integrity, background coherence, and plausible spatial relationships. For super-resolution, it recovers clearer window frames and wall textures than OmniSSR~\cite{r35} and OSRLLDM~\cite{r36}. Color consistency and glare comparisons appear in the supplementary material.

\noindent\textbf{Panoramic Editing.} Our method and Canvas360~\cite{r17} recover floor reflections in inpainting, with ours better reconstructing geometry and reflections under the table. In outpainting, ours produces more plausible furniture than Canvas360, while PanoDiffusion~\cite{r18} and PAR~\cite{r38} introduce material changes or geometric distortions. For object manipulation, our method and SE360~\cite{r76} place the picture above the sofa, unlike FLUX.1 Kontext-dev~\cite{r90}, which places it above the window; all methods erase the target sofa, but ours better preserves the neighboring sofa without cushions and restores clearer floor texture.

\noindent\textbf{Panoramic Perception.}
For depth estimation, our method preserves clearer plant and furniture boundaries than VGGT-360~\cite{r69}, PanDA~\cite{r58}, DAP~\cite{r48}, and MTPano~\cite{r13}. For normals, it captures finer furniture contours than PanoNormal~\cite{r7} and MTPano while maintaining consistent planar orientations. For instance segmentation, it better preserves object boundaries than gen2seg~\cite{r55}, Mask2Former~\cite{r66}, and MultiPanoWise~\cite{r59}. For panoramic understanding, our method better describes materials and spatial relationships, avoiding Qwen3.8-27B’s~\cite{r84} misidentification of floor tiles as wall decorations and hallucination of a spiral staircase.

\subsection{Ablation Studies}
Sky masking and discriminative regularization affect only normal estimation and instance segmentation, respectively. Accordingly, we train only the corresponding task branches, using both ERP and DF inputs and a shorter training schedule than for the full model. Within each task, the paired runs share the same initialization, training data, schedule, and random seed, and differ only in whether the relevant mechanism is enabled. Therefore, their absolute results are not directly comparable with those in Table~\ref{tab:panoramic_comparison}.

\noindent\textbf{Sky Mask for Surface Normals.} Since sky pixels lack well-defined surface orientations, we mask them in the normal loss. As shown in Table~\ref{tab:evaluation_sky_mask}, removing the mask degrades all four metrics for ERP and DF across 811 test images. Because sky masking affects only images containing sky, averaging over the full test set dilutes its impact. The effect is diluted across the full test set but more pronounced in urban scenes: accuracy within $11.25^\circ$ drops by 2.38\% and 3.00\%, while indoor degradation is 0.22\%--1.92\%.

\begin{table}[t]
    \centering
    \caption{Effect of sky masking}
 \label{tab:evaluation_sky_mask}
    \setlength{\tabcolsep}{3pt}
    \resizebox{\columnwidth}{!}{%
        \begin{tabular}{lcccc}
            \toprule
            Setting
            & Mean$\downarrow$
            & $<11.25^\circ\uparrow$
            & $<22.5^\circ\uparrow$
            & $<30^\circ\uparrow$ \\
            \midrule
            Ours (ERP), w/ Sky Mask
            & \cfirst 18.343
            & \cfirst 0.5052
            & \cfirst 0.7375
            & \cfirst 0.8146 \\
            Ours (ERP), w/o Sky Mask
            & 18.597
            & 0.4965
            & 0.7306
            & 0.8097 \\
            \midrule
            Ours (DF), w/ Sky Mask
            & \csecond 18.609
            & \csecond 0.5010
            & \csecond 0.7299
            & \csecond 0.8089 \\
            Ours (DF), w/o Sky Mask
            & 18.928
            & 0.4893
            & 0.7238
            & 0.8043 \\
            \bottomrule
        \end{tabular}%
    }
\end{table}

\noindent\textbf{Discriminative Regularization for Instance Segmentation.} The model predicts a color-coded map and recovers instance IDs by matching predicted colors to a palette. Discriminative regularization encourages distinct colors for different instances, helping separate instances that would otherwise merge and thereby primarily improving recall. As shown in Table~\ref{tab:evaluation_discriminative}, removing the regularizer causes the largest drops in recall-related metrics, while the effects on other metrics are slight. Metrics are averaged over images, except for mIoU$_{\mathrm{pt}}$, which is averaged over instances. Specifically, the recall-related metrics mIoU$_{\mathrm{pt}}$, mBO, and R@0.5 decrease by 5.50\%, 5.36\%, and 4.52\% for ERP, and by 5.00\%, 5.38\%, and 4.76\% for DF, respectively.

\begin{table}[t]
 \centering \caption{Effect of discriminative regularization}
    \label{tab:evaluation_discriminative}
    \setlength{\tabcolsep}{3pt}
    \resizebox{\columnwidth}{!}{%
        \begin{tabular}{lccccccc}
            \toprule
            Setting
            & $\mathrm{mIoU}_{\mathrm{pt}}\uparrow$
 & $\mathrm{mBO}\uparrow$
            & $\mathrm{P}@0.5\uparrow$
            & $\mathrm{R}@0.5\uparrow$
            & $\mathrm{RQ}\uparrow$
            & $\mathrm{SQ}\uparrow$
            & $\mathrm{PQ}\uparrow$ \\
            \midrule
            Ours (ERP), w/ regularization
            & \cfirst\textbf{0.382}
            & \cfirst\textbf{0.448}
            & \cfirst\textbf{0.598}
            & \cfirst\textbf{0.442}
            & \cfirst\textbf{0.493}
            & \cfirst\textbf{0.801}
            & \cfirst\textbf{0.398} \\
            Ours (ERP), w/o regularization
            & 0.361
            & 0.424
            & 0.584
            & 0.422
            & \csecond 0.487
            & \csecond 0.798
            & \csecond 0.395 \\
            \midrule
            Ours (DF), w/ regularization
            & \csecond 0.380
            & \csecond 0.446
            & \csecond 0.596
            & \csecond 0.441
            & \cfirst\textbf{0.493}
            & \cfirst\textbf{0.801}
            & \cfirst\textbf{0.398} \\
            Ours (DF), w/o regularization
            & 0.361
            & 0.422
            & 0.583
            & 0.420
            & 0.485
            & \csecond 0.798
            & 0.393 \\
            \bottomrule
        \end{tabular}%
    }    \vspace{-5pt}
\end{table}


\section{Conclusion}
We present Lorikeet, the first unified multimodal model for 13 panoramic photography, perception, and editing tasks. It supports prompt-guided image generation and view-consistent text generation, processing both unstitched dual-fisheye views and ERP panoramas with shared model weights and no task-specific heads or adapters. Experiments on our dataset and public benchmarks show competitive performance across tasks. In real-world stitching, Lorikeet also reduces color discrepancies and glare compared with consumer camera software, without task-specific training data. Object addition and erasure remain less competitive than strong panoramic editing methods, while gains in description consistency over strong understanding baselines are modest. Future work will improve editing and understanding through more diverse training data and refined training strategies within this unified framework. Overall, Lorikeet demonstrates the practical potential of unified generative modeling and provides a foundation for extending it to more tasks and larger scales.



\clearpage

\setcounter{section}{0}
\setcounter{figure}{0}
\setcounter{table}{0}
\setcounter{equation}{0}

\renewcommand{\thesection}{S\arabic{section}}
\renewcommand{\thefigure}{S\arabic{figure}}
\renewcommand{\thetable}{S\arabic{table}}
\renewcommand{\theequation}{S\arabic{equation}}

\def\theHsection{supp.\arabic{section}}
\def\theHsubsection{\theHsection.\arabic{subsection}}
\def\theHfigure{supp.\arabic{figure}}
\def\theHtable{supp.\arabic{table}}
\def\theHequation{supp.\arabic{equation}}

\maketitlesupplementary

\begin{figure}[t]
\centering
\includegraphics[width=\linewidth]{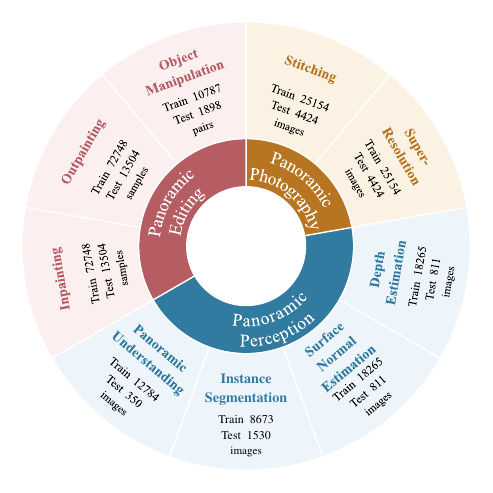}
\caption{Overview of the datasets used for panoramic photography, perception, and editing. Each task is annotated with its training and test set sizes. Counts are reported separately for each task. For inpainting and outpainting, each source image yields four samples, object editing samples are counted as image pairs.}
\label{fig:datasets}
\end{figure}

\section{Datasets}
Figure~\ref{fig:datasets} provides an overview of our datasets across panoramic photography, perception, and editing, showing the training and test set sizes for each task.
\label{supp:datasets}

\subsection{Panoramic Photography}
\noindent\textbf{Stitching and Super-Resolution.} Both tasks use a shared pool of panoramas covering indoor, urban, and natural scenes rendered using PanoInfinigen \cite{r45}, together with high-resolution panoramas captured in real-world environments. Each task uses 25,154 training images and 4,424 test images. Stitching takes front and rear fisheye views as input and produces a complete ERP panorama. For $2\times$ super-resolution, we downsample the source images to half their resolution and interpolate them back to the original resolution to construct low-resolution inputs, using the original images as targets.

\noindent\textbf{Stitching Dataset Construction.} In real-world captures, nearby objects that cross a stitching seam can cause parallax-induced distortions in the stitched panorama, compromising its reliability as a reference. To mitigate these artifacts, we acquire reference panoramas with a 360-degree camera and keep nearby objects away from the stitching seams during capture. We estimate depth for the real-world reference panoramas using DAP~\cite{r48} and use rendered depth for the PanoInfinigen scenes~\cite{r45}.

\begin{figure*}[!t]
    \centering
    \includegraphics[width=.92\linewidth]{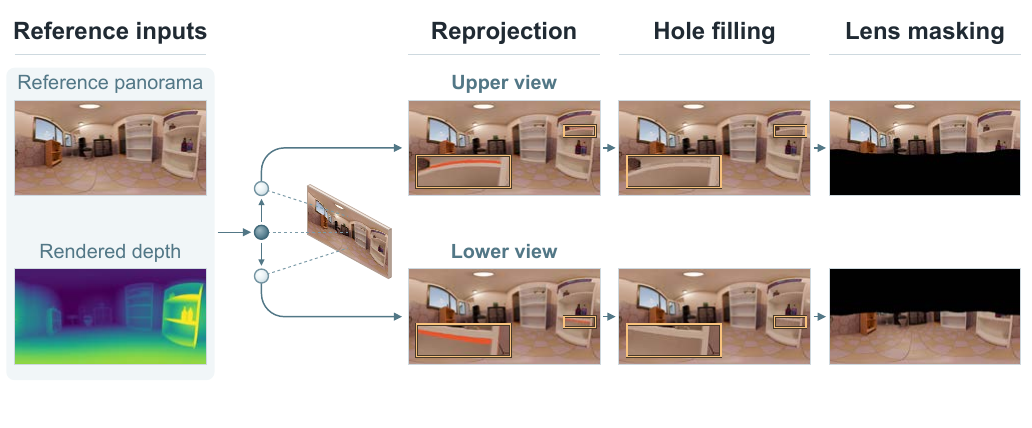}
    \caption{\textbf{Construction of a stitching pair.} The reference panorama and its depth are used to generate two displaced views. Orange marks warp holes, and black marks pixels outside each lens's coverage. The example uses rendered depth from PanoInfinigen.}
    \label{fig:supp_parallax_construction}
\end{figure*}

The complete reference panorama serves as the stitching target. As illustrated in Figure~\ref{fig:supp_parallax_construction}, we generate the two input views by reprojecting the reference panorama to two virtual lens centers using its depth map. We sample the baseline from 1.5 to 12\,cm to introduce parallax. After filling the holes left by reprojection, we apply a coverage mask to each view to simulate the field of view of the corresponding fisheye lens. For synthetic test datasets, we generate the two input views directly by rendering the same Blender scene from two spatially separated ERP cameras.

\subsection{Panoramic Perception}
\noindent\textbf{Depth and Surface Normal Estimation.} The training set contains 18,265 panoramas from three sources, comprising 11,977 indoor, natural, and urban scene images rendered using PanoInfinigen \cite{r45}, 5,248 images from the official Structured3D \cite{r46} training split, and 1,040 images from the official Stanford2D3D \cite{r47} training split. Our test set contains 811 PanoInfinigen panoramas excluded from training. For public benchmark evaluation, we follow MTPano~\cite{r13} and evaluate depth and surface normal estimation on the official test splits of Structured3D and Stanford2D3D.

\noindent\textbf{Instance Segmentation.} The dataset consists of street-view panoramas collected from three areas, with 8,673 training images and 1,530 test images. We partition the data by scene blocks. Instance annotations are rendered by the simulator, then recolored using a fixed palette after sorting instances by area.

\noindent\textbf{Panoramic Understanding.} We use Qwen3-VL-30B-A3B \cite{r67} to generate reference texts for 12,784 training images drawn from the panorama pool used for photography tasks. For evaluation, we use 350 test panoramas: 175 from the test split of this pool (105 PanoInfinigen renderings and 70 real-world panoramas), 150 from the Matterport3D test set \cite{r68}, and 25 newly captured real-world panoramas. Each test panorama is reoriented to the six cubemap directions, with each orientation represented as a complete ERP image.

\subsection{Panoramic Editing}
\noindent\textbf{Inpainting and Outpainting.} Both tasks draw their source images from the panorama pool used for photography tasks, with 18,187 training images and 3,376 test images. Four masks or camera configurations are independently sampled per image, yielding 72,748 training samples and 13,504 test samples for each task. Inpainting masks the source images using brush strokes, rectangles, ellipses, and scattered points, with randomly sampled occluded areas. Outpainting randomly selects one of ten camera configurations, comprising perspective cameras with six aspect ratios and four fisheye cameras, together with a viewing orientation. Only the region within the selected field of view is retained, while all remaining pixels are set to black. Both tasks take full-size ERP images as input and use the complete source panoramas as generation targets.


\begin{table*}[t]
    \centering
    \caption{Scene overlap between evaluation sets and training data across all tasks}
    \label{tab:scene_overlap}
    \setlength{\tabcolsep}{4pt}
    \resizebox{\textwidth}{!}{%
        \begin{tabular}{lccccccccc}
            \toprule
            & Stitching / SR & Understanding & Depth / Normals & Instance Seg. & In-/Outpainting & Object Manip. & Structured3D Val. / Test & Stanford2D3D \\
            \midrule
            Evaluation samples / split & 4,424 & 350 & 811 & 1,530 & 3,376 & 1,590 (1,898 pairs) & scene3000-3249 / 3250-3499 & area\_5 \\
            Scenes & 383 & 155 & 192 & 15 & 383 & 292 & 250 / 250 & 1 \\
            Overlapping scenes & 0 & 0 & 0 & 0 & 0 & 0 & 0 / 0 & 0 \\
            \bottomrule
        \end{tabular}%
    }
\end{table*}

\begin{table*}[t]
 \centering    \caption{Training recipe of Lorikeet.}
    \label{tab:training_recipe}
    \small
    \setlength{\tabcolsep}{5pt}
    \renewcommand{\arraystretch}{1.08}
    \begin{tabular}{lcc}
        \toprule
        & Stage I & Stage II \\
        \midrule
        \textbf{Hyperparameters} & & \\
        Peak learning rate & $2.2\times10^{-4}$ & $7.0\times10^{-5}$ \\
 LR scheduler & Linear warm-up, cosine decay to 0 & Linear warm-up, cosine decay to 0 \\
        Warm-up steps & 150 & 300 \\
        Training steps & 5K & 10K \\
        Batch size & 448 & 448 \\
        Gradient accumulation & 14 & 14 \\
        Optimizer & AdamW & AdamW \\
        Betas & $(0.9, 0.95)$ & $(0.9, 0.95)$ \\
        Weight decay & 0.05 & 0.05 \\
        Gradient clipping & 1.0 & 1.0 \\
        Precision & bf16 & bf16 \\
        Accelerators & 32 (4 nodes $\times$ 8) & 32 (4 nodes $\times$ 8) \\
        \midrule
        \textbf{Trainable modules} & & \\
        LLM & Frozen & Trainable \\
        Diffusion model & Frozen & Trainable \\
        Vision encoder & Frozen & Frozen \\
        VAE & Frozen & Frozen \\
        Connector, queries, projections, mask embeddings & Trainable & Trainable \\
        \midrule
        \textbf{Loss weights} & & \\
        Generative tasks $\lambda_t$ & 1.0 & 1.0 \\
        Understanding $\lambda_{\mathrm{und}}$ & 0.2 & 0.2 \\
        Discriminative regularization $\lambda$ & 0 & 0.1$^\dagger$ \\
        \bottomrule
    \end{tabular}
    \vspace{2pt}
    \begin{minipage}{\textwidth}
        \footnotesize
        Batch size denotes the number of samples per optimizer step
        (32 accelerators $\times$ 14 accumulation micro-steps).
        The 14 training tasks count object addition and removal separately.
        $^\dagger$ Linearly increased from 0 to 0.1 over the first 1,000 optimizer steps.
    \end{minipage}
\end{table*}

\noindent\textbf{Object Manipulation.} We construct paired data for text-guided panoramic object addition and erasure. Target objects are localized and segmented in source panoramas, then erased using an inpainting model. Reversing each image pair provides supervision for object addition. The dataset contains 10,787 training pairs, yielding 10,787 samples for each operation, and 1,898 test pairs. Sources include real-world and synthetic panoramas.

\subsection{Data Splits and Cross-Task Scene Overlap Analysis} 
\noindent\textbf{Data Splits.} Data splits are established before task-specific samples are generated. We partition the source ERP panoramas by scene, assigning all source images from each scene to either the training or test split. PanoInfinigen~\cite{r45} renderings are split by scene; consecutively captured real-world panoramas are split by blocks of 200 frames; Structured3D~\cite{r46} and Stanford2D3D~\cite{r47} follow their official splits; and urban street-view instance segmentation data are split by scene block. Samples for inpainting, outpainting, and panoramic understanding inherit the splits of their source panoramas. The understanding evaluation set includes 175 images from the test split of the shared image pool, with the remaining images drawn from the Matterport3D~\cite{r68} test set and newly captured panoramas, none of which are used for training. Forward and reverse image pairs for object addition and erasure derived from the same source image are always assigned to the same split. No task's training data contain the public test scenes of Structured3D or Stanford2D3D.

\noindent\textbf{Cross-Task Scene Overlap Analysis.} To assess cross-task scene overlap, we map all training and test samples to their source scenes using the split units described above. We then check scene overlap between each task's test set and each task's training set (Table~\ref{tab:scene_overlap}). All evaluation sets have zero scene overlap with the training data across all tasks.

\section{Training Details for Lorikeet} 
Table~\ref{tab:training_recipe} summarizes the training recipe. Training proceeds in two stages on 32 accelerators. In Stage I, the language model, diffusion model, vision encoder, and VAE are frozen, and only the connector, learnable queries, projection layers, and mask embedding layers are trained to align the language model with the diffusion model. Stage II initializes from the Stage I checkpoint and unfreezes the language model and diffusion model for joint fine-tuning, while the vision encoder and VAE remain frozen.

In both stages, each accelerator processes one sample from a single task per forward pass, and gradients are accumulated over 14 micro-steps, one for each task, before every optimizer step. Each optimizer step therefore contains 448 samples, with 32 samples from every task. The peak learning rate scales linearly with the number of accumulated tasks. The learning rate warms up linearly over the first 3\% of optimizer steps and then follows a cosine decay to zero. The loss weights are 1.0 for every generative task and 0.2 for panoramic understanding.

\begin{table*}[t]
    \centering
    \caption{\textbf{Comparison of single-task and unified training across panoramic tasks.}
 The better result for each metric and input format is highlighted. DF and ERP denote dual-fisheye and equirectangular projection inputs, respectively.
    In (g) and (h), subscripts $\mathrm{f}$, $\mathrm{m}$, and $\mathrm{k}$
    denote the full image, missing region, and known region, respectively.}
    \label{tab:single_vs_unified}

    \scriptsize
    \setlength{\tabcolsep}{2pt}
    \renewcommand{\arraystretch}{1.12}
    \newcommand{\stjtitle}[1]{\textbf{#1}\par\vspace{1pt}}

    \begin{minipage}[t]{0.492\textwidth}
        \centering
        \stjtitle{(a) Panoramic stitching}
        \begin{tabular*}{\linewidth}{@{\extracolsep{\fill}}llcccc@{}}
            \toprule
            Input & Training & PSNR$\uparrow$ & SSIM$\uparrow$
            & WS-SSIM$\uparrow$ & SSIM$_{\mathrm{ov}}\uparrow$ \\
            \midrule
            DF & Single-task & 29.04 & 0.8791 & 0.8642 & 0.8706 \\
            DF & Unified & \cfirst 29.76 & \cfirst 0.8894
                         & \cfirst 0.8758 & \cfirst 0.8816 \\
            \bottomrule
        \end{tabular*}
    \end{minipage}\hfill%
    \begin{minipage}[t]{0.492\textwidth}
        \centering
        \stjtitle{(b) Panoramic super-resolution}
        \begin{tabular*}{\linewidth}{@{\extracolsep{\fill}}llccccc@{}}
            \toprule
            Input & Training & WS-PSNR$\uparrow$ & WS-SSIM$\uparrow$
            & FID$\downarrow$ & LPIPS$\downarrow$ & DISTS$\downarrow$ \\
            \midrule
            ERP & Single-task & 29.474 & 0.8605 & 1.843 & 0.0375 & 0.0262 \\
            ERP & Unified & \cfirst 29.685 & \cfirst 0.8638 & \cfirst 1.793
                          & \cfirst 0.0361 & \cfirst 0.0251 \\
            \midrule
            DF & Single-task & 27.057 & 0.8192 & 2.616 & 0.0508 & 0.0315 \\
            DF & Unified & \cfirst 27.497 & \cfirst 0.8284 & \cfirst 2.478
                         & \cfirst 0.0478 & \cfirst 0.0299 \\
            \bottomrule
        \end{tabular*}
    \end{minipage}

    \par\vspace{3pt}\noindent
    \begin{minipage}[t]{0.492\textwidth}
        \centering
        \stjtitle{(c) Panoramic depth estimation}
        \begin{tabular*}{\linewidth}{@{\extracolsep{\fill}}llccccc@{}}
            \toprule
            Input & Training & AbsRel$\downarrow$ & RMSE$\downarrow$
            & $\delta_1\uparrow$ & $\delta_2\uparrow$ & $\delta_3\uparrow$ \\
            \midrule
            ERP & Single-task & 0.1120 & 2.5839 & 0.9222 & 0.9707 & 0.9844 \\
            ERP & Unified & \cfirst 0.0967 & \cfirst 2.4320 & \cfirst 0.9321
                          & \cfirst 0.9736 & \cfirst 0.9858 \\
            \midrule
            DF & Single-task & 0.1208 & 2.6727 & 0.9199 & 0.9695 & 0.9834 \\
            DF & Unified & \cfirst 0.1036 & \cfirst 2.5066 & \cfirst 0.9294
                         & \cfirst 0.9718 & \cfirst 0.9842 \\
            \bottomrule
        \end{tabular*}
    \end{minipage}\hfill%
    \begin{minipage}[t]{0.492\textwidth}
        \centering
        \stjtitle{(d) Surface normal estimation}
        \begin{tabular*}{\linewidth}{@{\extracolsep{\fill}}llcccc@{}}
            \toprule
            Input & Training & Mean$\downarrow$ & $<11.25^\circ\uparrow$
            & $<22.5^\circ\uparrow$ & $<30^\circ\uparrow$ \\
            \midrule
            ERP & Single-task & 15.124 & 0.6184 & 0.7976 & 0.8552 \\
            ERP & Unified & \cfirst 14.295 & \cfirst 0.6418
                          & \cfirst 0.8121 & \cfirst 0.8658 \\
            \midrule
            DF & Single-task & 15.287 & 0.6146 & 0.7940 & 0.8519 \\
            DF & Unified & \cfirst 14.428 & \cfirst 0.6370
                         & \cfirst 0.8092 & \cfirst 0.8642 \\
            \bottomrule
        \end{tabular*}
    \end{minipage}

    \par\vspace{3pt}\noindent
    \begin{minipage}[t]{0.700\textwidth}
        \centering
        \stjtitle{(e) Panoramic instance segmentation}
        \resizebox{\linewidth}{!}{%
            \begin{tabular}{@{}ll*{10}{c}@{}}
                \toprule
                Input & Training & mIoU$_{\mathrm{pt}}\uparrow$ & mBO$\uparrow$
                & mBO$_{\mathrm{seam}}\uparrow$ & mBO$_{\mathrm{wrap}}\uparrow$
                & mBO$_{\mathrm{polar}}\uparrow$ & P@0.5$\uparrow$
                & R@0.5$\uparrow$ & RQ$\uparrow$ & SQ$\uparrow$ & PQ$\uparrow$ \\
                \midrule
                ERP & Single-task & 0.437 & 0.502 & 0.659 & 0.720 & 0.573
                                  & 0.710 & 0.525 & 0.598 & 0.815 & 0.494 \\
                ERP & Unified & \cfirst 0.468 & \cfirst 0.534 & \cfirst 0.684
                              & \cfirst 0.742 & \cfirst 0.592 & \cfirst 0.770
                              & \cfirst 0.569 & \cfirst 0.649 & \cfirst 0.821
                              & \cfirst 0.540 \\
                \midrule
                DF & Single-task & 0.435 & 0.499 & 0.658 & 0.719 & 0.572
                                 & 0.710 & 0.521 & 0.596 & 0.815 & 0.492 \\
                DF & Unified & \cfirst 0.464 & \cfirst 0.531 & \cfirst 0.682
                             & \cfirst 0.740 & \cfirst 0.592 & \cfirst 0.766
                             & \cfirst 0.566 & \cfirst 0.646 & \cfirst 0.821
                             & \cfirst 0.537 \\
                \bottomrule
            \end{tabular}%
        }
    \end{minipage}\hfill%
    \begin{minipage}[t]{0.280\textwidth}
        \centering
        \stjtitle{(f) Panoramic understanding}
        \begin{tabular*}{\linewidth}{@{\extracolsep{\fill}}llcc@{}}
            \toprule
            Input & Training & $C\uparrow$ & R@1 (\%)$\uparrow$ \\
            \midrule
            ERP & Single-task & 0.8714 & 33.60 \\
            ERP & Unified & \cfirst 0.9055 & \cfirst 46.17 \\
            \bottomrule
        \end{tabular*}
    \end{minipage}

    \par\vspace{3pt}\noindent
    \resizebox{\textwidth}{!}{%
        \begin{tabular}{@{}ll*{16}{c}@{}}
            \toprule
            & & \multicolumn{8}{c}{\textbf{(g) Panoramic inpainting}}
              & \multicolumn{8}{c}{\textbf{(h) Panoramic outpainting}} \\
            \cmidrule(lr){3-10}
            \cmidrule(lr){11-18}
            Input & Training
            & PSNR$_{\mathrm{f}}\uparrow$ & SSIM$_{\mathrm{f}}\uparrow$
            & LPIPS$_{\mathrm{f}}\downarrow$
            & PSNR$_{\mathrm{m}}\uparrow$ & SSIM$_{\mathrm{m}}\uparrow$
            & LPIPS$_{\mathrm{m}}\downarrow$
            & PSNR$_{\mathrm{k}}\uparrow$ & SSIM$_{\mathrm{k}}\uparrow$
            & PSNR$_{\mathrm{f}}\uparrow$ & SSIM$_{\mathrm{f}}\uparrow$
            & LPIPS$_{\mathrm{f}}\downarrow$
            & PSNR$_{\mathrm{m}}\uparrow$ & SSIM$_{\mathrm{m}}\uparrow$
            & LPIPS$_{\mathrm{m}}\downarrow$
            & PSNR$_{\mathrm{k}}\uparrow$ & SSIM$_{\mathrm{k}}\uparrow$ \\
            \midrule
            ERP & Single-task
            & 23.59 & 0.8392 & 0.0969 & 17.36 & 0.5022 & 0.2027 & 33.38 & 0.9355
            & 13.98 & 0.4881 & 0.4450 & 12.98 & 0.3927 & 0.4667 & 29.87 & 0.8827 \\
            ERP & Unified
            & \cfirst 24.19 & \cfirst 0.8450 & \cfirst 0.0879
            & \cfirst 18.04 & \cfirst 0.5243 & \cfirst 0.1828
            & \cfirst 33.63 & \cfirst 0.9364
            & \cfirst 14.34 & \cfirst 0.4991 & \cfirst 0.4225
            & \cfirst 13.34 & \cfirst 0.4059 & \cfirst 0.4427
            & \cfirst 30.68 & \cfirst 0.8877 \\
            \bottomrule
        \end{tabular}%
    }
\end{table*}

\section{Effectiveness of Unified Multi-Task Training}
To assess the benefits of unified training over single-task training, we train a separate model for each panoramic task and compare it with the unified model reported in Table 1 of the main manuscript. Both settings use the same pretrained backbone, architecture, and parameter freezing strategy, and start from the same Stage I checkpoint. In Stage II, each single-task model receives supervision only for its target task, whereas the unified model follows the full multi-task training recipe. For super-resolution, depth estimation, surface normal estimation, and instance segmentation, each single-task model retains both dual-fisheye (DF) and equirectangular projection (ERP) input modes. For each target task, we match the data splits, preprocessing, losses, and regularization settings. Both settings use 10,000 optimizer updates, with 32 samples per target task and input mode in each update, yielding 320,000 sample presentations per branch during Stage II. The optimizer type, momentum, weight decay, and gradient clipping settings are identical. Learning-rate warmup and cosine decay are aligned by optimizer step. All models are evaluated on the same test sets with identical inference settings.

As shown in Table~\ref{tab:single_vs_unified}, unified training outperforms single-task training on every reported metric across all evaluated tasks and input modes. For depth estimation, AbsRel decreases by 13.7\% and 14.2\% for ERP and DF inputs, respectively. For surface normal estimation, the mean angular error decreases by $0.83^\circ$ for ERP and $0.86^\circ$ for DF, with higher accuracy at every reported angular threshold. For instance segmentation with ERP inputs, PQ rises from 0.494 to 0.540. For panoramic understanding, the rotation consistency score \(C\) increases from 0.8714 to 0.9055, while R@1 improves by 12.57 percentage points. Full-image PSNR increases by 0.72 dB for stitching, 0.60 dB for inpainting, and 0.36 dB for outpainting. Super-resolution improves on both reconstruction and perceptual metrics. These results show that, with the same initialization and matched amounts of target-task training, the unified model consistently outperforms the task-specific models across the evaluated panoramic tasks.

\begin{table*}[t]
    \centering
    \caption{Quantitative comparison on Stanford2D3D.}
    \label{tab:stanford2d3d}
    \resizebox{\textwidth}{!}{%
    \begin{tabular}{llccccccccc}
        \toprule
        & & \multicolumn{4}{c}{Surface Normal Estimation}
          & \multicolumn{5}{c}{Depth Estimation} \\
        \cmidrule(lr){3-6}
        \cmidrule(lr){7-11}
        Method & Venue/Year
        & Mean$\downarrow$
        & $<11.5^\circ\uparrow$
        & $<22.5^\circ\uparrow$
        & $<30^\circ\uparrow$
        & AbsRel$\downarrow$
        & RMSE$\downarrow$
        & $\delta_1\uparrow$
        & $\delta_2\uparrow$
        & $\delta_3\uparrow$ \\
        \midrule
        DA$^{2}$ \cite{r57} & Preprint 2025
        & -- & -- & -- & --
        & \cfirst 0.0616 & 0.4261
        & \cfirst 97.27 & \cfirst 98.96 & \csecond 99.36 \\
        PanDA \cite{r58} & CVPR 2025
        & -- & -- & -- & --
        & 0.0879 & 0.5989 & 93.96 & 98.56 & 99.33 \\
        MultiPanoWise \cite{r59} & CVPRW 2024
        & -- & -- & -- & --
        & \csecond 0.0649 & \csecond 0.3892 & 94.51 & -- & -- \\
        HUSH \cite{r60} & CVPR 2025
        & 11.191 & 74.60 & 83.80 & 87.80
        & 0.0782 & \cfirst 0.3332 & 93.84 & 98.49 & 99.29 \\
        GESS \cite{r64} & NeurIPS 2024
        & -- & -- & -- & --
        & 0.1200 & 0.3900 & 86.50 & 98.80 & 99.10 \\
        InvPT \cite{r61} & ECCV 2022
        & 12.740 & 76.34 & 82.87 & 85.26
        & 0.1207 & 0.5810 & 87.75 & 97.19 & 98.66 \\
        BridgeNet \cite{r62} & TPAMI 2025
        & 12.840 & 76.29 & 82.67 & 85.15
        & 0.1198 & 0.5834 & 87.97 & 97.38 & 98.92 \\
        TaskPrompter \cite{r63} & ICLR 2023
        & 12.390 & 76.28 & 82.62 & 85.33
        & 0.1171 & 0.5792 & 88.29 & 97.50 & 99.06 \\
        MTPano \cite{r13} & SIGGRAPH 2026
        & \cfirst 9.706 & \csecond 80.65 & \csecond 86.61 & \csecond 89.11
        & 0.0675 & 0.4317 & 96.86 & \csecond 98.81 & \cfirst 99.37 \\
        Ours (w/o ensemble) & \multicolumn{1}{c}{--}
        & \csecond 9.974 & \cfirst 80.69 & \cfirst 87.25 & \cfirst 89.83
        & 0.0788 & 0.5663 & \csecond 96.96 & 98.55 & 99.06 \\
        Ours (w/ ensemble) & \multicolumn{1}{c}{--}
        & -- & -- & -- & --
        & 0.0659 & 0.4046 & 96.93 & 98.58 & 99.18 \\
        \bottomrule
    \end{tabular}%
    }
        \vspace{2pt}
    \begin{minipage}{\textwidth}
        \footnotesize
        The $11.5^\circ$ column label follows MTPano's paper;
        evaluation uses $11.25^\circ$, consistent with MTPano's
        code and Table~1(d) of the main manuscript.
    \end{minipage}
\end{table*}

\begin{table*}[t]
    \centering
    \caption{Quantitative comparison on Structured3D.}
    \label{tab:structured3d}
    \resizebox{\textwidth}{!}{%
    \begin{tabular}{llccccccccc}
        \toprule
        & & \multicolumn{4}{c}{Surface Normal Estimation}
          & \multicolumn{5}{c}{Depth Estimation} \\
        \cmidrule(lr){3-6}
        \cmidrule(lr){7-11}
        Method & Venue/Year
        & Mean$\downarrow$
        & $<11.5^\circ\uparrow$
        & $<22.5^\circ\uparrow$
        & $<30^\circ\uparrow$
        & AbsRel$\downarrow$
        & RMSE$\downarrow$
        & $\delta_1\uparrow$
        & $\delta_2\uparrow$
        & $\delta_3\uparrow$ \\
        \midrule
        DA$^{2}$ \cite{r57} & Preprint 2025
        & -- & -- & -- & --
        & 0.0831 & 0.1600 & 95.71 & 98.00 & 98.77 \\
        PanDA$^{*}$ \cite{r58} & CVPR 2025
        & -- & -- & -- & --
        & \csecond 0.0379 & 0.1534 & 98.47 & 99.58 & \csecond 99.82 \\
        PanoNormal \cite{r7} & ICXR 2025
        & 5.562 & 86.68 & 91.01 & 93.08
        & -- & -- & -- & -- & -- \\
        MultiPanoWise \cite{r59} & CVPRW 2024
        & 5.940 & -- & -- & --
        & 0.0557 & 0.1932 & 97.62 & 98.22 & 98.85 \\
        PanoFormer \cite{r12} & ECCV 2022
        & 7.250 & -- & -- & --
        & 0.0861 & 0.3918 & 93.87 & -- & -- \\
        HUSH \cite{r60} & CVPR 2025
        & 7.014 & 83.40 & 89.90 & 92.60
        & 0.0459 & 0.2577 & 97.76 & 99.22 & 99.61 \\
        InvPT \cite{r61} & ECCV 2022
        & 5.991 & 87.81 & 91.18 & 92.71
        & 0.0421 & 0.1515 & 97.99 & 98.97 & 99.37 \\
        BridgeNet \cite{r62} & TPAMI 2025
        & 5.988 & 87.72 & 91.20 & 92.78
        & 0.0418 & 0.1492 & 98.17 & 99.01 & 99.42 \\
        TaskPrompter \cite{r63} & ICLR 2023
        & 5.962 & 87.88 & 91.44 & 93.02
        & 0.0414 & \csecond 0.1428 & 98.33 & 99.38 & 99.65 \\
        MTPano \cite{r13} & SIGGRAPH 2026
        & \csecond 3.850 & \csecond 91.66 & \csecond 94.89 & \csecond 96.05
        & \cfirst 0.0248 & \cfirst 0.0968
        & 99.27 & \cfirst 99.74 & \cfirst 99.87 \\
        Ours$^{*}$ (w/o ensemble) & \multicolumn{1}{c}{--}
        & \cfirst 3.754 & \cfirst 93.55 & \cfirst 97.08 & \cfirst 98.10
        & 0.0528 & 0.2441 & \csecond 99.28 & \csecond 99.65 & 99.80 \\
        Ours$^{*}$ (w/ ensemble) & \multicolumn{1}{c}{--}
        & -- & -- & -- & --
        & 0.0425 & 0.1692 & \cfirst 99.29 & \csecond 99.65 & \csecond 99.82 \\
        \bottomrule
    \end{tabular}%
    }
    \vspace{2pt}
    \begin{minipage}{\textwidth}
        \footnotesize
        $^{*}$ Trained on a subset of the Structured3D training split.
        The $11.5^\circ$ column label follows MTPano's paper;
        evaluation uses $11.25^\circ$, consistent with MTPano's
        code and Table~1(d) of the main manuscript.
    \end{minipage}
\end{table*}

\section{Performance on Public Datasets} We  follow MTPano~\cite{r13} and evaluate on Stanford2D3D~\cite{r47} and Structured3D~\cite{r46} datastes (Tables~\ref{tab:stanford2d3d} and \ref{tab:structured3d}).
For surface normal estimation, our method achieves the highest accuracies at all three angular thresholds on both datasets, reaching 80.69\%, 87.25\%, and 89.83\% on Stanford2D3D, and 93.55\%, 97.08\%, and 98.10\% on Structured3D, respectively. Our mean angular error of $9.974^\circ$ on Stanford2D3D is closer to MTPano's $9.706^\circ$ than those of the other compared methods, while our method achieves the lowest error of $3.754^\circ$ on Structured3D. 

For depth estimation, we aggregate three predictions generated with different initial noise and report both single-sample and ensemble results. On Stanford2D3D, our method achieves competitive $\delta_1$ and $\delta_2$ accuracies. Our ensemble achieves an AbsRel of 0.0659, close to the best result and better than most compared methods, with an RMSE of 0.4046 that also outperforms most baselines. On Structured3D, our method achieves competitive $\delta_1$, $\delta_2$, and $\delta_3$ accuracies, while MTPano retains an advantage in AbsRel and RMSE. Our training uses only 5,248 Structured3D images, compared with the 20,041 used by MTPano.

\section{Additional Details of Discriminative Regularization for Instance Segmentation}
The regularizer is applied to both instance segmentation arms (Dual-fisheye (DF) and ERP inputs). Let
$\widehat{\mathbf{x}}=\mathcal{D}(\widehat{\mathbf{z}}_0) \in\mathbb{R}^{H\times W\times 3}$
be the decoded clean estimate in the normalized RGB space, where $\mathcal{D}$ is the frozen VAE decoder and $\widehat{\mathbf{z}}_0$ is the clean-latent estimate, consistent with the main manuscript. 

Let $\Omega_k$ be the set of pixels $p$ of the $k$-th ground-truth instance. Unlabeled pixels are ignored. Instances smaller than 64 pixels are excluded to avoid unstable instance-mean estimates. At most the 128 largest instances are kept, and $K$ denotes the number of retained instances. With the instance mean
$\boldsymbol{\mu}_k=\frac{1}{|\Omega_k|}\sum_{p\in\Omega_k}\widehat{\mathbf{x}}_p$,
the regularizer follows the discriminative loss of De Brabandere et al.~\cite{r89}
and, as in gen2seg~\cite{r55}, is computed on predicted colors:
\begin{equation}
\begin{aligned}
\mathcal{L}_{\mathrm{ins}}
=(1-\sigma)\Bigg[
&\frac{1}{K}\sum_k\frac{1}{|\Omega_k|}
  \sum_{p\in\Omega_k}
  \big[\|\widehat{\mathbf{x}}_p-\boldsymbol{\mu}_k\|-\delta_v\big]_+^2\\
&+\frac{1}{K(K-1)}\sum_{k\ne l}
  \big[\delta_d-\|\boldsymbol{\mu}_k-\boldsymbol{\mu}_l\|\big]_+^2\\
&+\frac{\gamma}{K}\sum_k\|\boldsymbol{\mu}_k\|
\Bigg],
\end{aligned}
\end{equation}
where  $\sigma\in(0,1)$ is the noise level, $\|\cdot\|$ is the $\ell_2$ norm, $[\cdot]_+=\max(\cdot,0)$,
$\delta_v=0.10$ and $\delta_d=0.20$ are the pull and push margins, and
$\gamma=10^{-3}$.

The first term pulls pixels toward their instance mean, the second pushes the means of different instances apart, and the third weakly regularizes the means to limit drift. 

For predictions that exactly match the ground-truth palette map, all pixels within each instance have the same color, so the pull loss is zero. The push loss is also zero because the minimum distance between palette colors is approximately $0.266$, which exceeds the push margin $\delta_d=0.20$. 
The regularizer is applied only when $K\geq2$.

The instance regularizer is added to the flow-matching objective with coefficient $\lambda$, which is linearly increased to $0.1$ over the first 1000 optimizer steps of the second stage.

\begin{figure*}[!t]
    \centering
    \includegraphics[width=\textwidth]{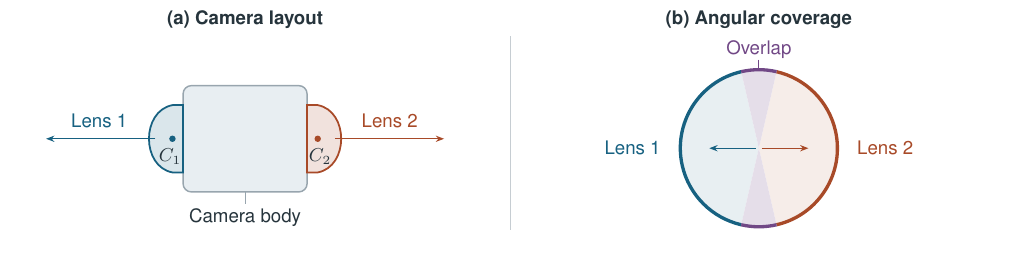}
    \caption{\textbf{Dual-fisheye camera layout.} The two lenses face opposite directions. The purple sectors show where their angular coverage overlaps.}
    \label{fig:supp_dual_fisheye_rig}
    \vspace{12pt}
    \includegraphics[width=\textwidth]{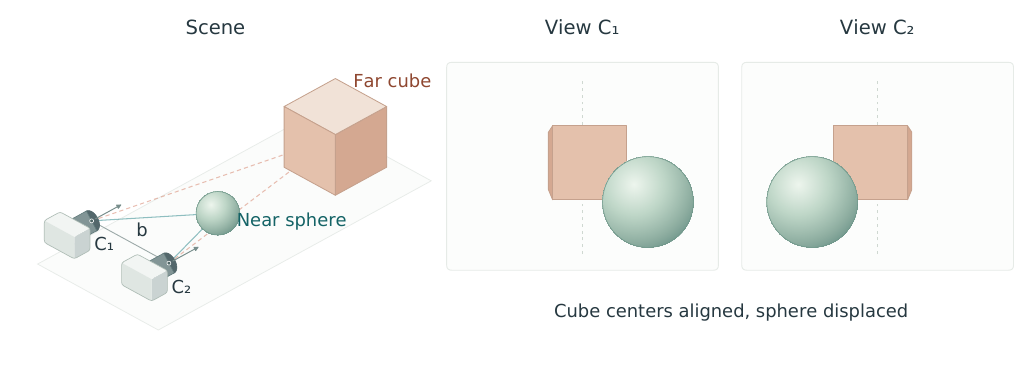}
    \caption{\textbf{Parallax from separated optical centers.} When the two views are aligned at the far cube, the near sphere remains displaced.}
    \label{fig:supp_stitch_extra_geometry}
\end{figure*}

\section{Effect of Camera Baseline Information}
For dual-fisheye (DF) inputs, the prompt specifies the ground-truth camera baseline, defined as the distance between the optical centers of the two fisheye lenses. To assess the contribution of baseline information, we replace only the ground-truth baseline statement with an unknown-baseline statement at inference time, keeping all other settings fixed. The known-baseline setting provides the true value, e.g., “The camera baseline is 0.109 meters.” The unknown-baseline setting uses “The camera baseline is unknown.” 
This experiment is restricted to DF inputs, as ERP inputs do not involve a stereo baseline and always use the unknown-baseline statement.

For depth estimation, we evaluate on 811 images from our test set, using three initial noise realizations for ensembling, consistent with the main manuscript. Since baseline information primarily affects absolute scale, we report metric RMSE without scale alignment. As shown in Table~\ref{tab:baseline_information}, removing camera baseline information increases depth RMSE and reduces stitching SSIM. Stitching is evaluated on all 4,424 test images. These results suggest that the model benefits to some extent from true camera baseline information in both tasks.

\begin{table}[t]
    \centering
    \caption{Effect of camera baseline information on depth estimation and panoramic stitching with DF inputs.}
    \label{tab:baseline_information}
    \small
    \begin{tabular*}{\columnwidth}{@{\extracolsep{\fill}}lcc}
        \toprule
        Baseline & Depth estimation & Panoramic stitching \\
                 & RMSE $\downarrow$ & SSIM $\uparrow$ \\
 \midrule
        Known   & \cfirst\textbf{2.6277} & \cfirst\textbf{0.8894} \\
        Unknown & 2.6403 & 0.8758 \\
        \bottomrule
    \end{tabular*}
\end{table}

\begin{figure*}[!t]
    \centering
    \includegraphics[width=\textwidth]{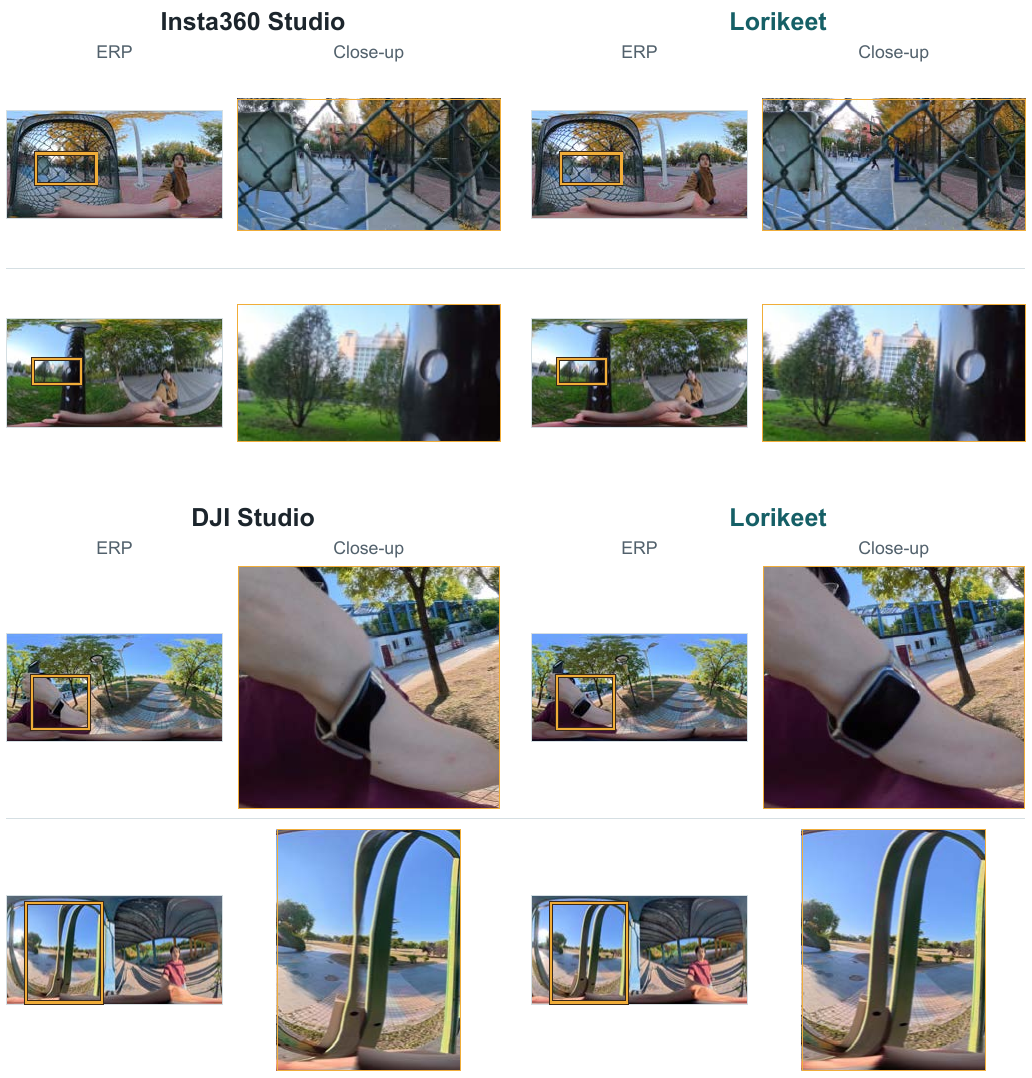}
    \caption{\textbf{Near-field stitching on real captures.}
    The footage was captured with Insta360 X5 and DJI Osmo 360 cameras.
    The commercial results use the AI stitching options in Insta360 Studio and DJI Studio, respectively.
    Boxes locate matching close-ups.}
    \label{fig:supp_stitch_commercial_selected}
\end{figure*}

\begin{figure*}[!t]
    \centering
    \includegraphics[width=\textwidth]{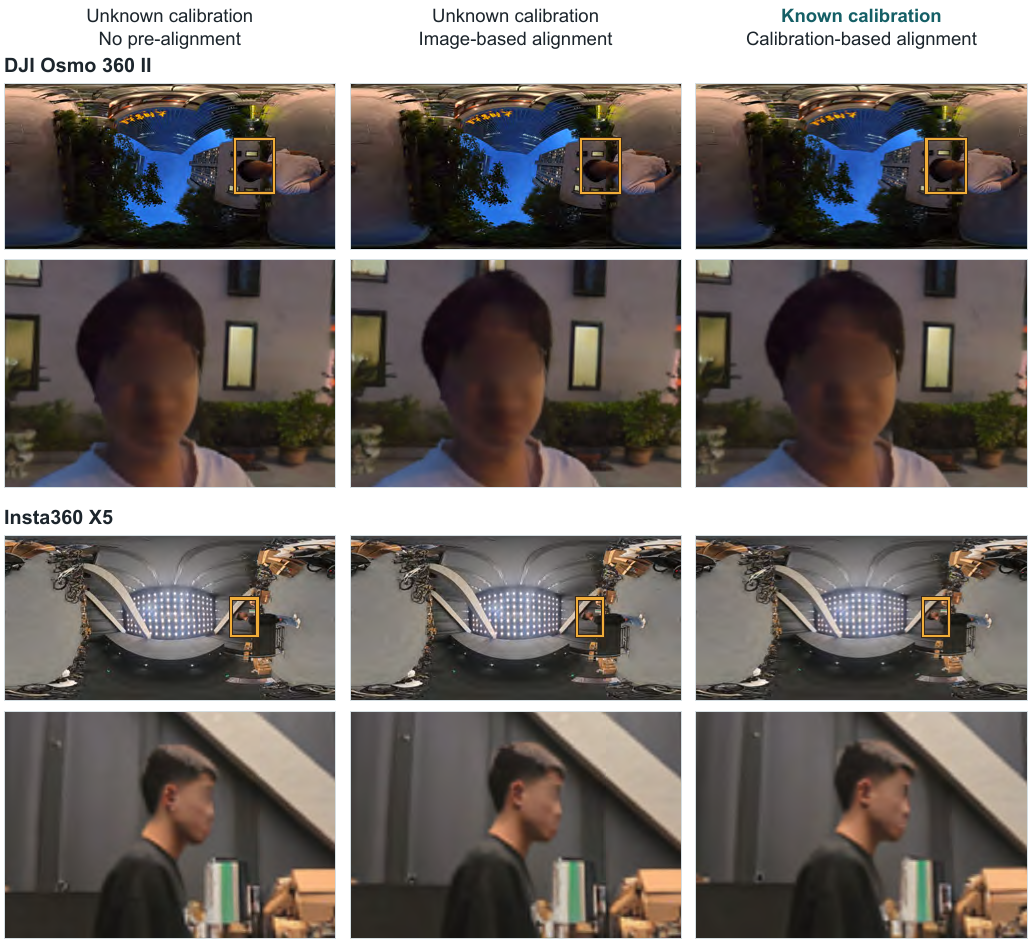}
    \caption{\textbf{Stitching for unseen camera models under known and unknown calibration settings.}
    The DJI Osmo 360 II and Insta360 X5 are considered unseen camera models, as the training dataset contains no samples captured with either model.}
    \label{fig:supp_stitch_extra_unknown_lens}
\end{figure*}

\section{Dual-Fisheye Stitching on Real Cameras}
\label{supp:stitching_geometry}

A dual-fisheye camera uses two back-to-back lenses, each covering more than a hemisphere (Figure~\ref{fig:supp_dual_fisheye_rig}). Lens intrinsics and relative orientation map the overlapping views onto a common ERP grid. The separation between the optical centers causes parallax between the projected views, which increases at close range. In Figure~\ref{fig:supp_stitch_extra_geometry}, aligning the far cube leaves the near sphere displaced. Optical-flow warping can produce ghosting when foreground and background require different alignments. At very close range, occlusion can leave parts of an object visible in only one view, leading to breaks at the seam. Figure~\ref{fig:supp_stitch_commercial_selected} shows these kinds of artifacts in commercial stitching results.

Lorikeet handles these mismatches by synthesizing a panorama from a virtual viewpoint midway between the optical centers. Given the two views and their validity masks, it infers where objects should appear from that viewpoint and completes partially observed regions. In Figure~\ref{fig:supp_stitch_commercial_selected}, this yields continuous fence wires and coherent watch and rail contours, avoiding the breaks and distortions visible in Insta360 Studio and DJI Studio.

\noindent\textbf{Generalization across cameras.}\label{supp:camera_generalization}
We evaluate Lorikeet’s stitching performance on footage captured with camera models not seen during training.
Figure~\ref{fig:supp_stitch_extra_unknown_lens} compares three settings that differ
in the alignment method and in whether exact camera calibration parameters are available.
For each scene, all three settings use the same Lorikeet model and the same
synchronized fisheye frame pair.

\noindent\textbf{(i) Unknown calibration, no pre-alignment.} We use a nominal $200^\circ$ equidistant projection with back-to-back lens orientations.
\textbf{(ii) Unknown calibration, image-based alignment.} We keep the nominal projection and estimate a relative rotation from cross-lens matches in another frame of the same video.
\textbf{(iii) Known calibration.} We project using calibrated lens intrinsics and relative orientation.


Lorikeet produces coherent stitched panoramas on all three camera models unseen during training. For the two models also evaluated without exact calibration parameters, the stitched panoramas remain visually close to those obtained with known calibration, providing further evidence of generalization under more challenging conditions. The most noticeable differences occur on nearby faces at the stitching seam, which appear slightly narrower when calibration is unknown, particularly in the DJI close-up.


\onecolumn


\clearpage
\section{Additional Qualitative Results}
\label{supp:qualitative}

\subsection{Panoramic Photography}
\label{supp:qualitative_photography}
\noindent\textbf{Stitching}
\begin{figure}[!ht]
    \centering
    \includegraphics[width=\linewidth]{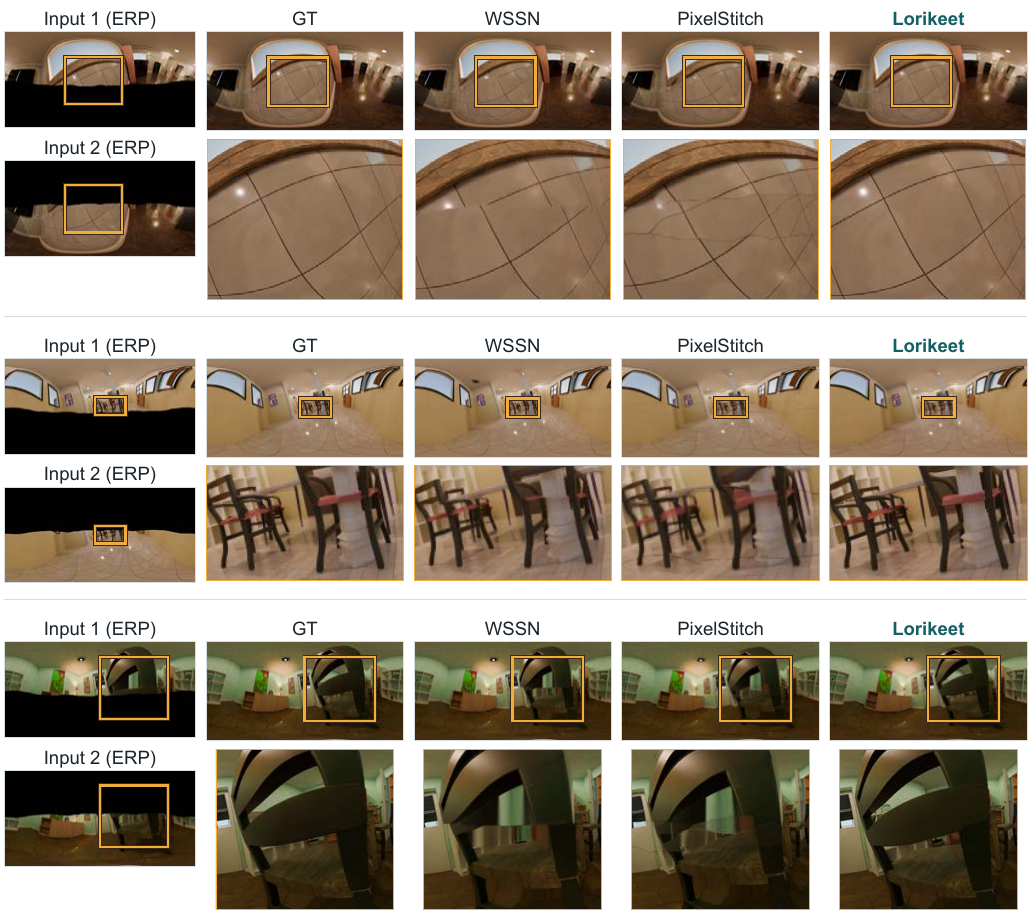}
    \caption{Qualitative comparison of panoramic stitching. We compare Lorikeet with WSSN~\cite{r32} and PixelStitch~\cite{r22}.} 
    \label{supp:final_stitch}
\end{figure}
\clearpage
\noindent\textbf{Super-resolution}
\begin{figure}[!ht]
    \centering
    \includegraphics[width=\linewidth]{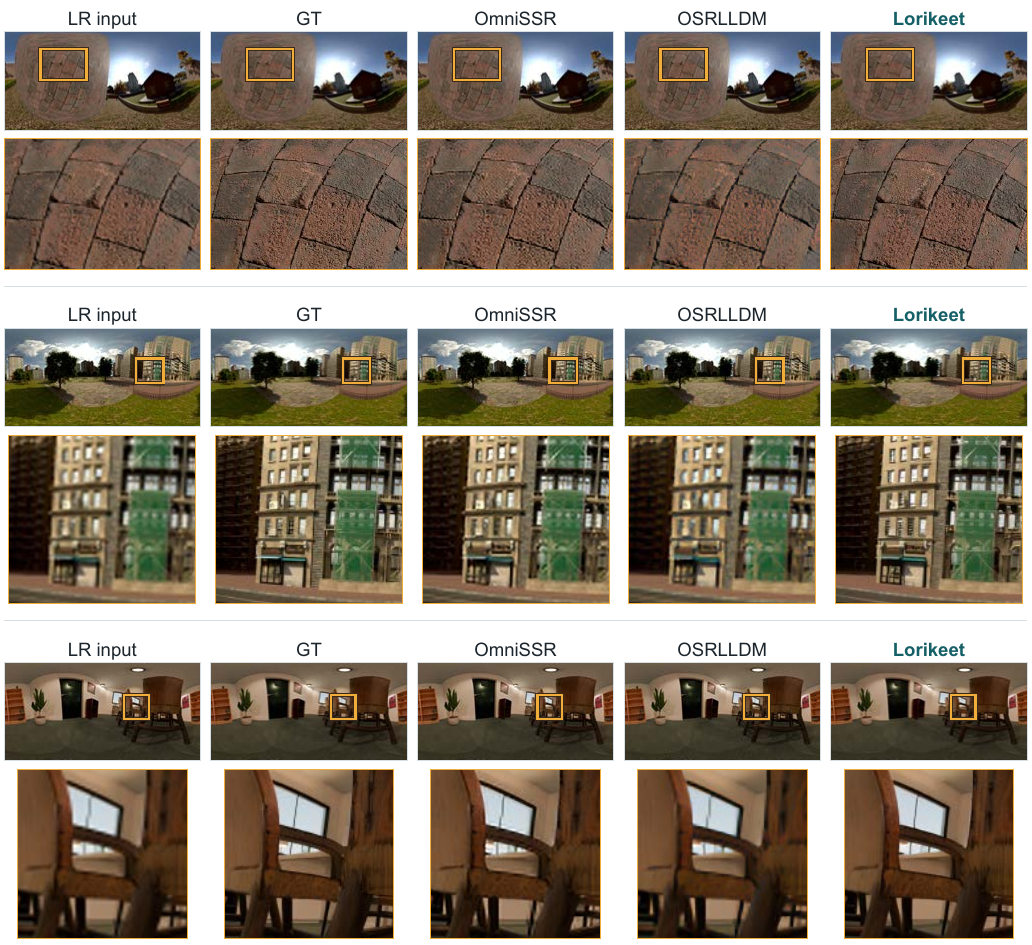}
    \caption{Qualitative comparison of panoramic super-resolution. We compare Lorikeet with OmniSSR~\cite{r35} and OSRLLDM~\cite{r36}.}
    \label{supp:final_sr}
\end{figure}
\clearpage

\subsection{Panoramic Perception}
\label{supp:qualitative_perception}
\noindent\textbf{Depth estimation}
\begin{figure}[!ht]
    \centering
    \includegraphics[width=\linewidth]{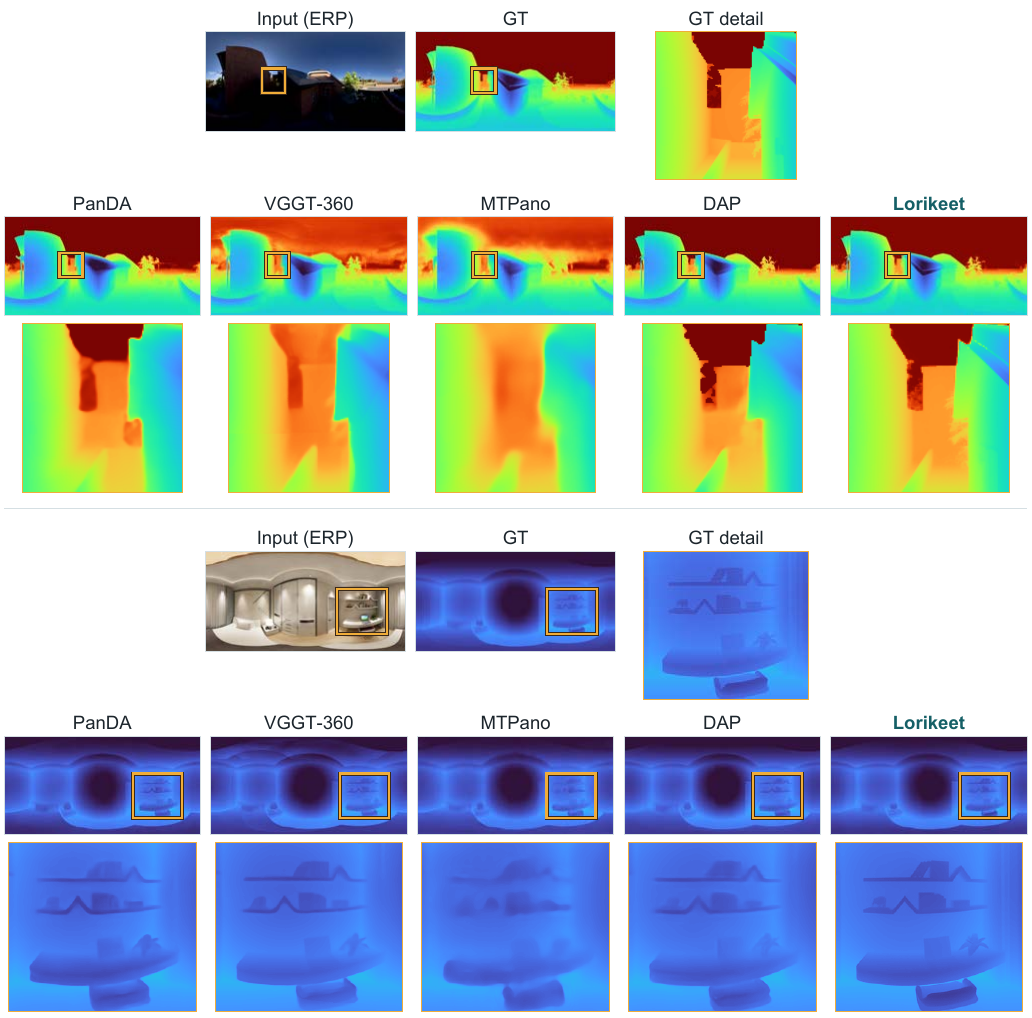}
    \caption{Qualitative comparison of panoramic depth estimation. We compare Lorikeet with PanDA~\cite{r58}, VGGT-360~\cite{r69}, MTPano~\cite{r13}, and DAP~\cite{r48}.}
    \label{supp:final_depth}
\end{figure}
\clearpage
\noindent\textbf{Surface normal estimation}
\begin{figure}[!ht]
    \centering
    \includegraphics[width=\linewidth]{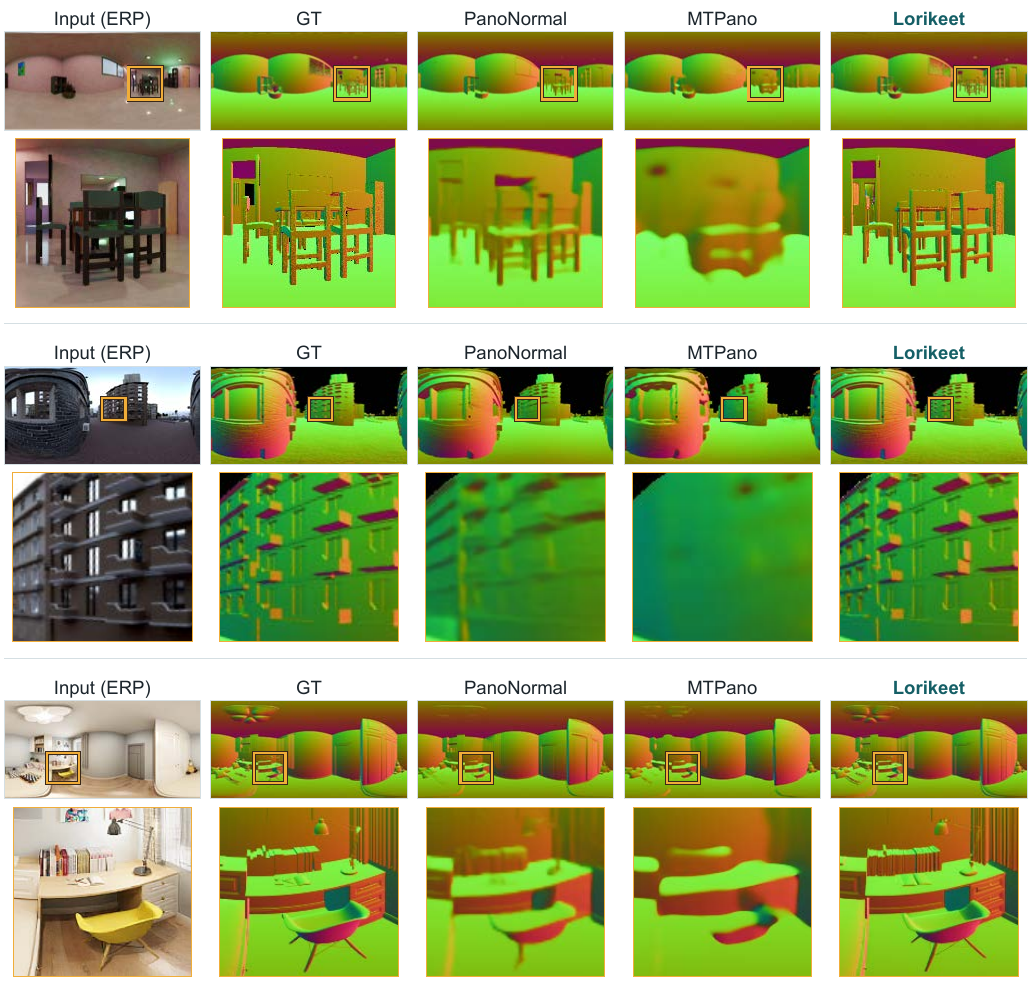}
    \caption{Qualitative comparison of panoramic surface normal estimation. We compare Lorikeet with PanoNormal~\cite{r7} and MTPano~\cite{r13}.}
    \label{supp:final_normal}
\end{figure}
\clearpage
\noindent\textbf{Instance segmentation}
\begin{figure}[!ht]
    \centering
    \includegraphics[width=\linewidth]{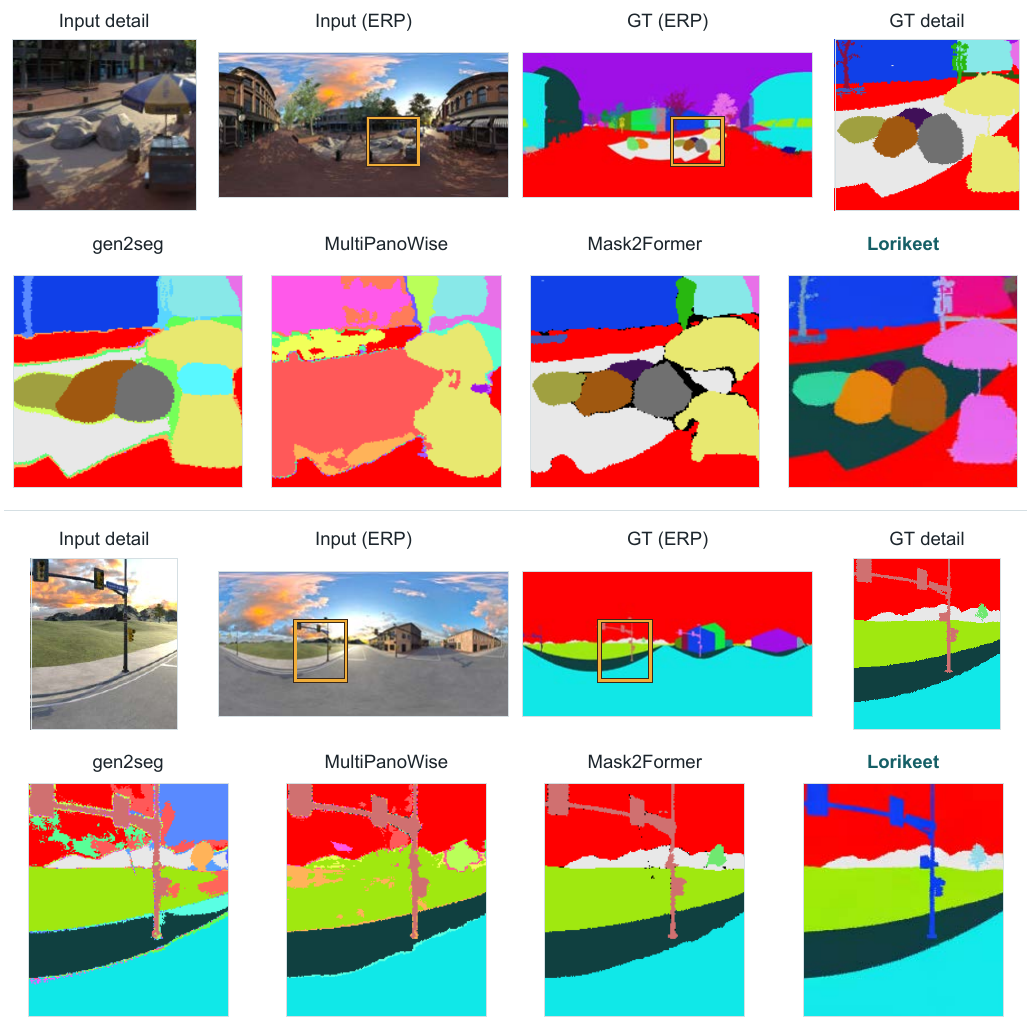}
    \caption{Qualitative comparison of panoramic instance segmentation. We compare Lorikeet with gen2seg~\cite{r55}, MultiPanoWise~\cite{r59}, and Mask2Former~\cite{r66}.} 
    \label{supp:final_seg}
\end{figure}
\clearpage

\subsection{Panoramic Editing}
\label{supp:qualitative_editing}
\noindent\textbf{Inpainting}
\begin{figure}[!ht]
    \centering
    \includegraphics[width=\linewidth]{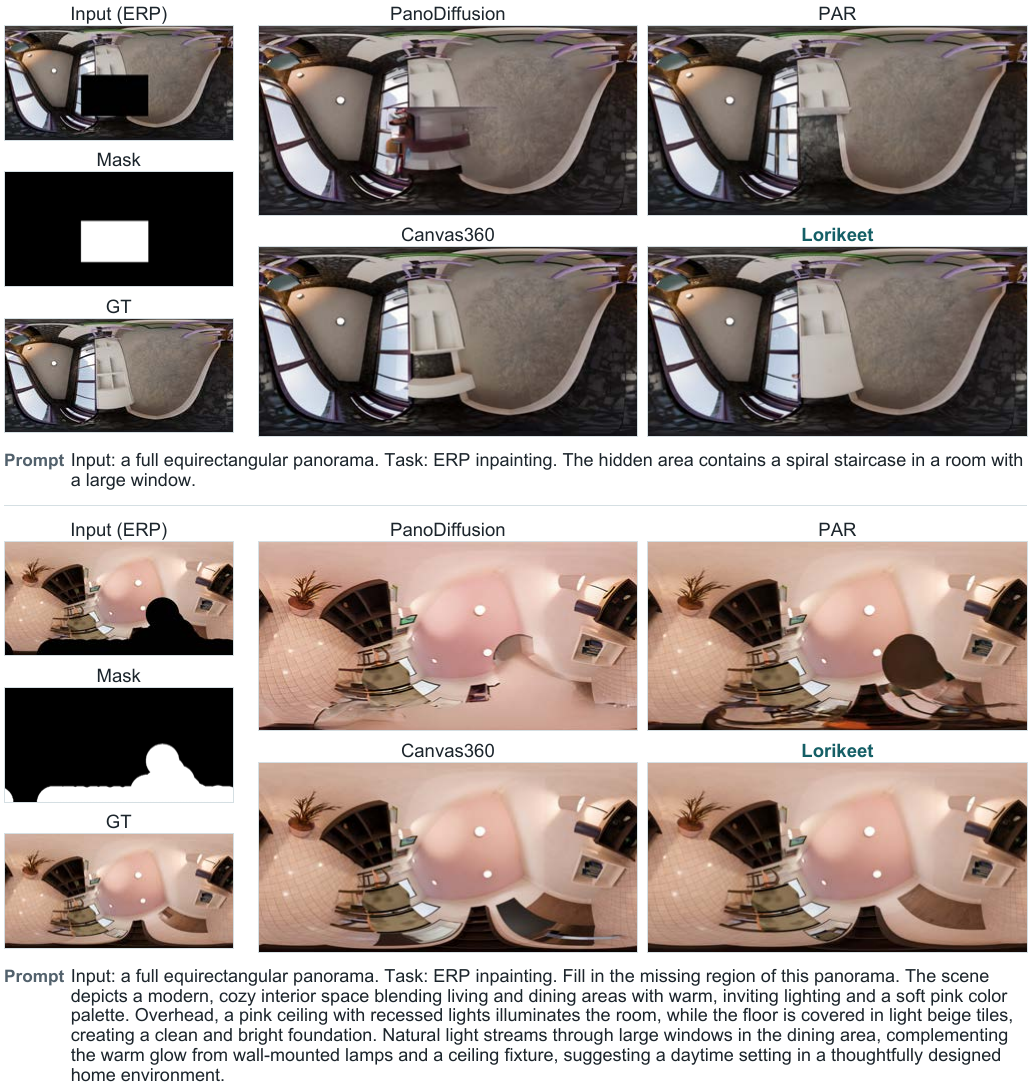}
    \caption{Qualitative comparison of panoramic inpainting. We compare Lorikeet with PanoDiffusion~\cite{r18}, PAR~\cite{r38}, and Canvas360~\cite{r17}.  White mask pixels mark the area to reconstruct. Our method generates more natural-looking content.}
    \label{supp:final_inpainting}
\end{figure}
\clearpage
\noindent\textbf{Outpainting}
\begin{figure}[!ht]
    \centering
    \includegraphics[width=\linewidth]{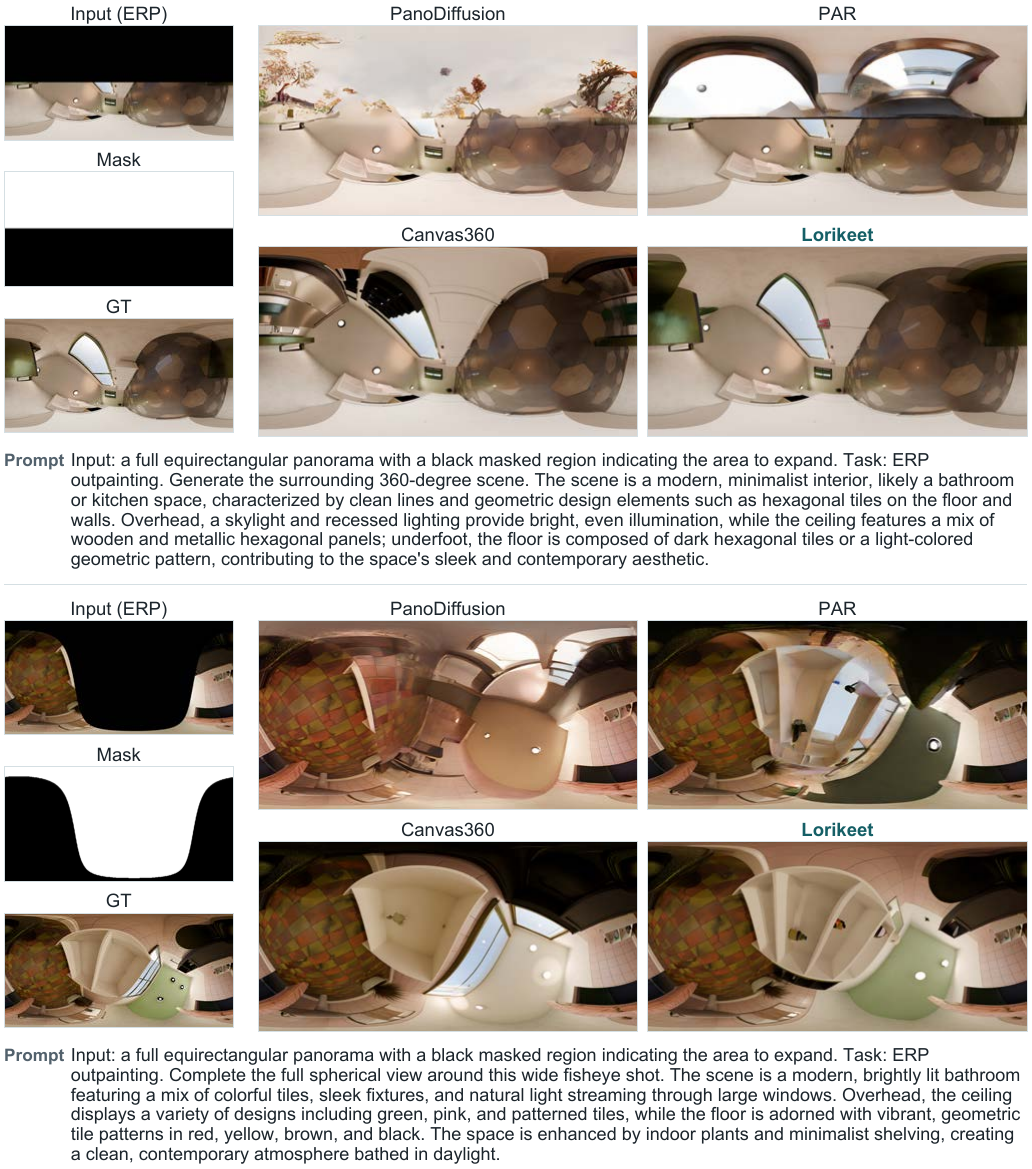}
    \caption{Qualitative comparison of panoramic outpainting. We compare Lorikeet with PanoDiffusion~\cite{r18}, PAR~\cite{r38}, and Canvas360~\cite{r17}. White mask pixels indicate the unobserved region to extend. Our method generates more natural-looking content.}
    \label{supp:final_outpainting}
\end{figure}
\clearpage
\noindent\textbf{Object manipulation}
\begin{figure}[!ht]
    \centering
    \includegraphics[width=0.92\linewidth]{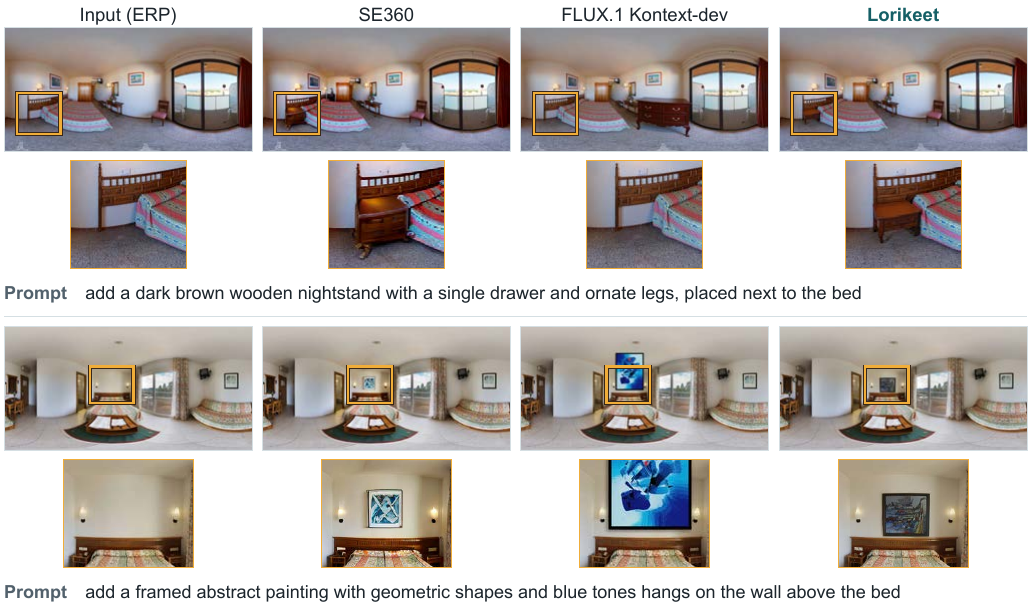}
    \caption{Qualitative comparison of addition. We compare Lorikeet with SE360~\cite{r76} and FLUX.1 Kontext-dev~\cite{r90}. Our method generates target objects that fit more naturally into the scene.}
    \label{supp:final_addition}
    \vspace{5pt}
    \includegraphics[width=0.92\linewidth]{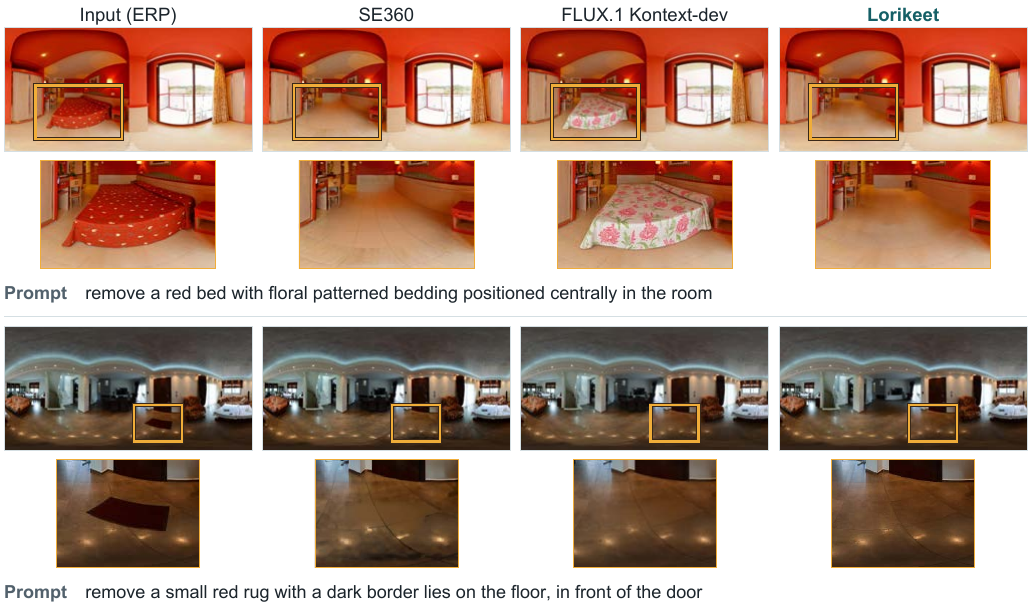}
    \caption{Qualitative comparison of erasure. We compare Lorikeet with SE360~\cite{r76} and FLUX.1 Kontext-dev~\cite{r90}. Our method accurately removes the target object while preserving the original floor texture.}
    \label{supp:final_erasure}
\end{figure}
\clearpage

\subsection{Panoramic Understanding}
\label{supp:qualitative_understanding}
\begin{figure}[!ht]
    \centering
    \includegraphics[width=\linewidth]{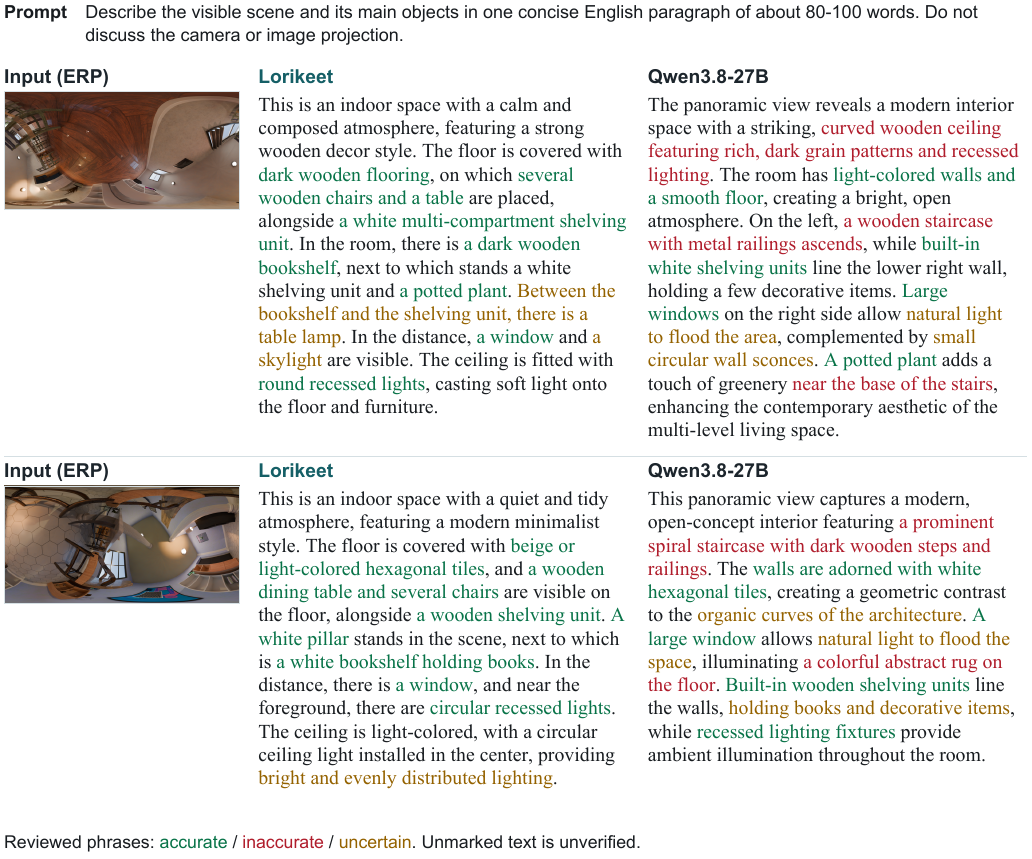}
    \caption{Comparison of panoramic understanding. Each example shows the input panorama and the full descriptions generated by Lorikeet and Qwen3.8-27B~\cite{r84} (the strongest panoramic understanding baseline in the main manuscript).}
    \label{supp:final_understanding}
\end{figure}
\clearpage

\subsection{Glare and Color Consistency}
\label{supp:qualitative_glare}
\begin{figure}[!ht]
    \centering
    \includegraphics[width=\linewidth]{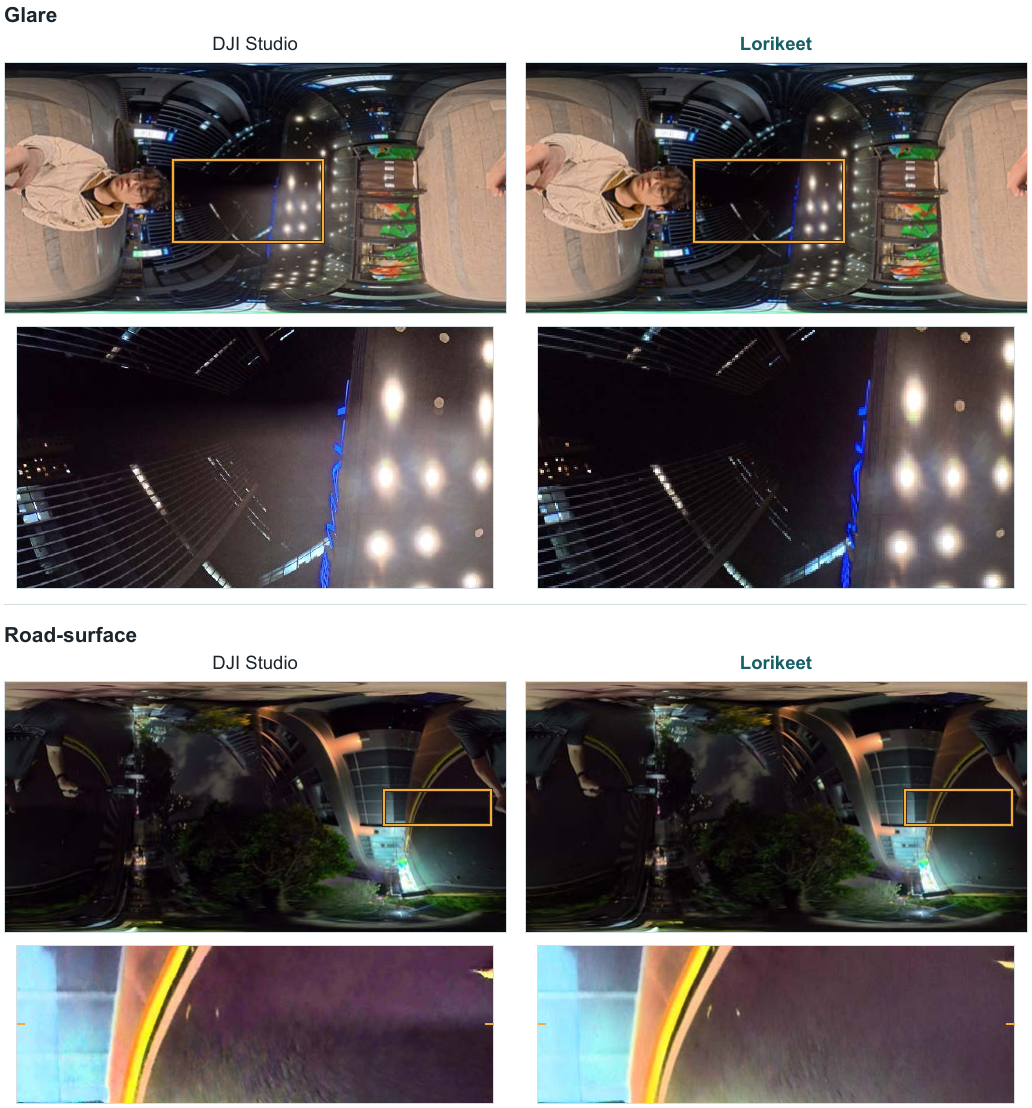}
        \caption{Comparison with consumer-camera in glare (top) and color consistency (bottom). Exposure was adjusted equally in both road-surface close-ups to make color shifts at the seam easier to see.}
    \label{supp:final_glare}
\end{figure}
\clearpage

\twocolumn





{
    \small
    \bibliographystyle{ieeenat_fullname}
    \bibliography{main}
}
\end{document}